\documentclass[10pt,letterpaper]{article}
\usepackage[T1]{fontenc}
\usepackage{lmodern}
\usepackage[letterpaper,textwidth=6.53in,textheight=9.1in,centering,headheight=15pt,headsep=15pt,footskip=26pt]{geometry}
\usepackage{amsmath,amssymb,amsthm,mathtools,bm}
\usepackage{microtype,graphicx,booktabs,array,tabularx,multirow,enumitem,placeins}
\usepackage{caption,subcaption,fancyhdr,xcolor}
\usepackage[unicode,bookmarksnumbered,pdfdisplaydoctitle]{hyperref}
\usepackage{bookmark}
\usepackage{cleveref}
\definecolor{ink}{HTML}{163452}
\definecolor{sea}{HTML}{006963}
\hypersetup{colorlinks=true,linkcolor=ink,citecolor=sea,urlcolor=sea,
pdftitle={Learning near-identity transport from unlabelled particle snapshots},
pdfauthor={Estelle Li, Wanli Cheng, Jasper Wong},
pdfsubject={Statistical resolution, convex residual maps and stochastic forecasting}}
\newtheorem{theorem}{Theorem}[section]
\newtheorem{proposition}[theorem]{Proposition}
\newtheorem{lemma}[theorem]{Lemma}
\newtheorem{corollary}[theorem]{Corollary}
\theoremstyle{definition}
\newtheorem{definition}[theorem]{Definition}

\theoremstyle{remark}

\numberwithin{equation}{section}
\allowdisplaybreaks[2]
\newcommand{\phaseT}{\mathbb T^d}
\newcommand{\phaseE}{\mathbb E}
\newcommand{\phaseW}{\mathcal W}
\newcommand{\phaseR}{\mathcal R}
\newcommand{\phaseK}{\mathcal K}
\title{Learning near-identity transport\\[3pt]from unlabelled particle snapshots}
\author{Estelle Li\textsuperscript{1}\qquad
        Wanli Cheng\textsuperscript{2}\qquad
        Jasper Wong\textsuperscript{3}}
\date{}
\newcommand{\contact}[2]{\textsuperscript{#1}\href{mailto:#2}{\texttt{#2}}}
\makeatletter
\renewcommand{\maketitle}{%
  \thispagestyle{plain}
  \begin{center}
    {\color{ink}\LARGE\bfseries \@title\par}
    \bigskip
    {\large\bfseries \@author\par}
    \medskip
    {\small
    \textsuperscript{1}School of Computational Science and Engineering, Georgia Institute of Technology\\
    \textsuperscript{2}Faculty of Computing \& Data Sciences, Boston University\\
    \textsuperscript{3}Department of Computer Sciences, University of Wisconsin--Madison\par}
    \smallskip
    {\small\contact{1}{eli6211@gatech.edu}\qquad
           \contact{2}{cwl1997@bu.edu}\qquad
           \contact{3}{jw345@uwmadison.edu}\par}
  \end{center}%
}
\makeatother

\begin{document}
\maketitle

\begin{abstract}
A population can move very little even when its particles travel far. We study how accurately two unlabelled snapshots, taken a time $h$ apart, determine the optimal transport displacement per unit time. For smooth inverse maps on the torus we derive matching minimax bounds with an unknown source density. Let $N$ be the size of each sample and set the nominal speed to one. For independent samples, the minimax velocity risk vanishes exactly when $Nh^2\to\infty$. With repeated observations and a mean squared movement bound of order $h$ or $h^2$, the corresponding conditions are $Nh\to\infty$ and $N\to\infty$, respectively. When the same particles move short distances, subtracting the clouds cancels much of the low-frequency noise even after the labels are lost. Under a second-order expansion, two lags reduce the worst-case squared temporal bias from order $h^2$ to order $h^4$. For potentials formed from a fitted isotropic quadratic and a maximum of $J$ affine functions, the minimax squared field risk has an additional term of order $J^{-2/d}$. For a slow diffusion with fast forcing, the forecast may require a contraction even when the microscopic dynamics add noise. We compare forecasts in simulated chemotaxis and trading systems.
\end{abstract}


\section{Introduction}\label{sec:intro}

A microscope records the positions of the same cells twice, but we cannot match individual cells across the images. Even the difference of the two sample means carries information about the shared population. In one dimension, let $Y=X+h\theta+\xi$, with centred noise $\xi$ independent of $X$ and of variance $\sigma^2$. For $N$ independent copies of the pair, a random permutation of the second image leaves $(\overline Y-\overline X)/h$ unchanged. Its variance is
\[
 \frac{\sigma^2}{Nh^2}\quad\text{for repeated observations},\qquad
 \frac{2\operatorname{Var}X+\sigma^2}{Nh^2}\quad\text{for independent samples from the same marginals}.
\]
If $\sigma^2$ shrinks with $h$, the two variances can differ by orders of magnitude. Does the same advantage persist when we estimate a spatial field?

Let $T_{t,h}$ be the quadratic optimal map from the position law $\mu_t$ to $\mu_{t+h}$. Linearized optimal transport (LOT) expresses the change as a field on the initial population,
\begin{equation}\label{eq:opening}
 V_{t,h}=\frac{T_{t,h}-\mathrm{Id}}{h},
 \qquad \|V_{t,h}\|_{L^2(\mu_t)}=\frac{W_2(\mu_t,\mu_{t+h})}{h}.
\end{equation}
A cell that repeatedly reverses direction can travel far while contributing little to the displacement in \eqref{eq:opening}. Karris et al.~\cite{karris} use an intermediate observation lag to estimate the collective velocity and forecast the distribution. A shorter lag reduces the time discretization error, but dividing by $h$ amplifies sampling noise. How much of that noise cancels when we subtract the two empirical measures? The answer depends on how far individual particles move during the interval.

In our periodic Sobolev model, let $\tau=ha$ denote the displacement scale at nominal speed $a$, and suppose the mean squared distance travelled by a particle is at most $C_0/b^2$. When at least one frequency is resolved, the squared error contributed by each retained mode $k$ in our lower bound is of order
\[
 \frac{1}{N\tau^2(b^2+|k|^2)}.
\]
At long wavelengths the empirical difference cancels noise. At short wavelengths the elliptic transport equation attenuates it. Summing across these scales produces a logarithmic factor in dimension two. Theorem~\ref{thm:phase} gives the full risk, including small signals for which even one mode is unresolved. Observing all the matches in the least favourable experiment leaves the rate unchanged.

Two further choices affect a forecast. With observations at $0,h,2h$, both secants can be evaluated at the same starting point. Their leading time errors then cancel, but their sampling errors persist (Theorem~\ref{thm:temporal}). If we store the fitted potential as a scalar multiple of $|x|^2$ plus a maximum of $J$ affine functions, the squared velocity risk incurs a further cost of order $J^{-2/d}$ (Theorem~\ref{thm:joint}). The cost of finding a fit depends on how rapidly successive empirical problems change. Reusing a fit reduced the mean gradient count from 119 to 36 on persistent clouds, but raised it from 123 to 142 on successive snapshots with a switch in the dynamics (Table~\ref{wm:tracktab}).

\paragraph{Relation to earlier work.}
Quadratic transport provides the gradient structure used here \cite{brenier,mccann}. The minimax theory for smooth maps \cite{hr}, plug-in estimators \cite{plugin,deb}, entropic methods \cite{pnw} and results for more general function classes \cite{ic:divol} treat several ways of estimating a map from samples. Our independent-cloud rate at fixed signal recovers the familiar high-dimensional exponent. In a short burst the whole displacement class shrinks and the two samples can be dependent. Estimating the two marginals separately and adding their errors loses the covariance of their increments. We keep this covariance through an exact elliptic identity, related to stability and linearization arguments in \cite{stability,clt,potential}.

Transport coordinates have also been used to find steady states of stochastic particle systems \cite{vandecasteele}. Kim~\cite{kim} studies prediction of a future law under temporal smoothness in Wasserstein space. We study the velocity at the origin of a short burst. Even exact knowledge of that velocity can leave the future law ambiguous. Sections~\ref{sl:slow} and~\ref{ap:apps} examine the roles of fast fluctuations and hidden states, respectively.

Throughout, $F_\#\mu$ denotes pushforward, $W_2^2$ is the infimum of the expected squared distance over couplings, and $\asymp$ denotes upper and lower bounds up to positive constants independent of the asymptotic parameters. We use $h$ for the observation lag and $\Delta$ for the forecast horizon.

\section{Statistical resolution of a short transport step}\label{sec:phase}

Let $d,N$ be positive integers. Use the unit torus $\phaseT=\mathbb R^d/\mathbb Z^d$ with geodesic distance $\mathrm d$ and uniform probability $dx$. Let $e_k(x)=\exp(-2\pi i k\cdot x)$, $\widehat f_k=\int e_k f\,dx$ and
$\|f\|_{H^s}^2=\sum_{k\in\mathbb Z^d}(1+|k|^2)^s|\widehat f_k|^2$.
Unweighted $L^2$ norms refer to $dx$, with squares summed over components. Fix $s>1+d/2$, $0<m<1<M$, $P>1$ and $R>0$. The source densities and inverse fields range over
\begin{align}
 \mathcal P&=\{p:\textstyle\int p=1,\ m\le p\le M,\ \|p\|_{H^s}\le P\},\nonumber\\
 \phaseW&=\{w=\nabla u:\ u\text{ periodic},\ \textstyle\int u=0,\ \|w\|_{H^s}\le R\}.\label{eq:classes}
\end{align}
The periodic potential excludes constant translations, which a uniform source would conceal. For $h,a>0$ and $\tau=ha$ put
\begin{equation}\label{eq:inverse}
 S_w(y)=y-\tau w(y),\qquad F_w=S_w^{-1},\qquad
 v_w(x)=\frac{F_w(x)-x}{\tau}=w(F_w(x)).
\end{equation}
We use these lifts on $\mathbb R^d$ and their induced maps on the torus. The target is $q_w\,dy=(F_w)_\#(p\,dx)$ and the velocity in \eqref{eq:opening} is $a v_w$. By Cauchy--Schwarz in the Fourier series, $\|w\|_\infty,\|Dw\|_{\infty,\mathrm{op}}\le C_{s,d}R$. Fix $\tau_0\le1$ with $\tau_0 C_{s,d}R\le1/4$ and take $0<\tau\le\tau_0$.

\begin{lemma}[Inverse coordinates]\label{lem:chart}
The lifts are $C^1$ diffeomorphisms commuting with integer translations, and $F_w$ is the optimal map for squared torus distance. Moreover,
\begin{align}
 q_w(y)&=p(S_w(y))\det DS_w(y),\qquad W_2(p\,dx,q_w\,dy)=\tau\|v_w\|_{L^2(p)},\label{eq:dens}\\
 c\|w-z\|_2&\le\|v_w-v_z\|_{L^2(p)}\le C\|w-z\|_2,\qquad w,z\in\phaseW.\label{eq:equiv}
\end{align}
\end{lemma}
\begin{proof}
The equation $y=x+\tau w(y)$ is a contraction and $DS_w$ has spectrum in $[3/4,5/4]$. The inverse function theorem and periodicity give the first assertion. Substitution yields \eqref{eq:dens} for the density, with $m(3/4)^d\le q_w\le M(5/4)^d$. Set $Q(y)=|y|^2/2-\tau u(y)$. Both $|y|^2/2-Q(y)$ and $|x|^2/2-Q^*(x)$ are periodic, as one sees by translating the variable in the conjugate. Fenchel's inequality bounds their sum by $|x-y|^2/2$ for every pair of lifts. Equality holds at $y=F_w(x)$, where $|y-x|\le1/4$, so this graph attains the torus cost. Conversely an optimal coupling must give equality for a minimizing lift almost surely. Strict convexity forces $y=F_w(x)$ for that lift. Finally,
\[
 |S_z(F_w(x))-S_z(F_z(x))|=\tau|(w-z)(F_w(x))|.
\]
Divide by $\tau$ and use the uniform Lipschitz bounds for $S_z,F_z$. Integrating the square against $p$ replaces $F_w(x)$ by $y$ with density $q_w$, proving \eqref{eq:equiv}.
\end{proof}

\begin{definition}[Observation model]\label{def:cloud}
For $1\le b\le1/\tau$, draw $N$ independent copies of a pair $(X,Y)$ with the above marginal densities and
\begin{equation}\label{eq:movement}
 \phaseE\,\mathrm d(X,Y)^2\le C_0 b^{-2},\qquad C_0=4(d+1).
\end{equation}
We observe only the empirical measures $P_N,Q_N$. The parameter set consists of all admissible triples of source, field and coupling. In the independent experiment we set $b=1$ and require $X,Y$ to be independent.
\end{definition}

The estimator may use the fixed class bounds and $h,a,b$. The movement constraint restricts the admissible couplings and can exclude fields at a given $p,b$. The same pair of marginals can arise under several designs. For $a=1$, the choices $b=h^{-1/2}$ and $b=h^{-1}$ allow root mean squared movements of order $\sqrt h$ and $h$, respectively. The constants below may depend on $d,s,m,M,P,R,C_0$.

\subsection{Minimax risk}

Put $A=N\tau^2$, $\phaseK_K=\{k\in\mathbb Z^d:0<|k|_\infty\le K\}$ and
\[
 V_b(K)=\sum_{k\in\phaseK_K}\frac{1}{b^2+|k|^2},\qquad
 B_b(t)=\frac{t^{2s+d}}{b^2+t^2}.
\]
Let $K_\star$ be the largest positive integer with $B_b(K_\star)\le A$, or zero if no such integer exists. Define
\begin{equation}\label{eq:risk}
 \phaseR(A,b)=
 \begin{cases}
  1,& K_\star=0,\\
  \min\{1,V_b(K_\star)/A\},&K_\star\ge1.
 \end{cases}
\end{equation}

\begin{theorem}[Statistical resolution]\label{thm:phase}
In Definition~\ref{def:cloud}, including the independent experiment at $b=1$,
\begin{equation}\label{eq:minimax}
 \inf_{\widehat v}\sup_{p,w,\mathrm{coupling}}
 \phaseE\|\widehat v-v_w\|_{L^2(p)}^2\asymp\phaseR(A,b).
\end{equation}
The lower bound holds even for a known uniform source with all pair identities revealed. The upper bound uses just the two empirical measures. The squared risks for $a v_w$ and $F_w$ in the common lift acquire factors of $a^2$ and $\tau^2$, respectively. For some fixed $r_0>0$, the same order $\phaseR(A,b)$ holds for the minimax risk under the relative loss
\[
 \frac{\|\widehat F-F_w\|_{L^2(p)}^2}{W_2^2(p\,dx,q_w\,dy)}
 \quad\text{on the class }\|w\|_2\ge r_0.
\]
\end{theorem}

Sections~\ref{sec:est} and~\ref{sec:lb} prove the two bounds. A lower signal threshold is essential for relative loss. Fix $p=1$ and any nonzero $w_0\in\phaseW$. For independent clouds at $\lambda w_0$ and $2\lambda w_0$ the two target densities converge uniformly to one by \eqref{eq:dens}. Their product experiments thus approach one another in total variation at fixed $N$ as $\lambda\downarrow0$. By Lemma~\ref{lem:chart} their separation remains comparable to either displacement. Testing the two alternatives therefore gives a positive worst-case relative risk for every $N$ if arbitrarily small signals are allowed.

\begin{corollary}[Resolution regimes]\label{cor:regimes}
The minimax risk for $v_w$ tends to zero if and only if $Ab^2\to\infty$. It stays bounded away from zero whenever $Ab^2$ is bounded. For $Ab^2\ge1$ the orders are
\begin{equation}\label{eq:regimes}
 \phaseR(A,b)\asymp
 \begin{cases}
 (Ab^2)^{-2s/(2s+d)},& A\le b^{2s+d-2},\\
 (Ab)^{-1},& A>b^{2s+d-2},\ d=1,\\
 [1+\log(A/b^{2s})]/A,& A>b^{2s+d-2},\ d=2,\\
 A^{-2s/(2s+d-2)},& A>b^{2s+d-2},\ d\ge3.
 \end{cases}
\end{equation}
\end{corollary}
\begin{proof}
The shell $|k|_\infty=j$ contains $(2j+1)^d-(2j-1)^d\asymp j^{d-1}$ frequencies. Thus $V_b(K)\asymp K^d/b^2$ for $K\le b$ and $V_b(K)\asymp b^{d-2}+\int_b^K t^{d-3}\,dt$ for $K\ge b$. The increasing function $B_b$ crosses $b^{2s+d-2}/2$ at $b$ and its doubling ratio lies in $[2^{2s+d-2},2^{2s+d}]$. Up to constants the cutoff is $(Ab^2)^{1/(2s+d)}$ below the transition and $A^{1/(2s+d-2)}$ above it. Substitution gives \eqref{eq:regimes}. The first shell, or the zero cutoff, proves necessity. For sufficiency the displayed orders vanish when $Ab^2\to\infty$. In the upper regime $Ab^2\le A^{1+2/(2s+d-2)}$, so $A$ itself diverges there.
\end{proof}

\begin{table}[tbp]
\centering\small
\caption{Particle counts at unit speed as $h\downarrow0$. The last column gives the smallest order of $N$ for root mean squared velocity error $O(h)$. Here $D=(d-2)_+$ and $L_d(h)=1+\mathbf1_{\{d=2\}}\log(1/h)$.}
\label{tab:counts}
\begin{tabular*}{.97\linewidth}{@{\extracolsep{\fill}}llll@{}}
\toprule
Design & $b$ & Consistency & Root error of order $h$\\
\midrule
Independent & $1$ & $Nh^2\to\infty$ & $h^{-4-D/s}L_d(h)$\\
Diffusive & $h^{-1/2}$ & $Nh\to\infty$ & $h^{-3-d/s}$ for $s\ge2$\\
Short movement & $h^{-1}$ & $N\to\infty$ & $h^{-2-d/s}$\\
\bottomrule
\end{tabular*}
\end{table}
Table~\ref{tab:counts} separates two questions. Consistency alone requires fewer particles than a root mean squared error of order $h$. For this precision, the first line of \eqref{eq:regimes} requires $Ab^2\asymp h^{-2-d/s}$ and applies if $h^{-1/s}\lesssim b$. The only remaining diffusive case, $d=1$ and $3/2<s<2$, gives $N\asymp h^{-7/2}$ by the second line.

\section{Inverting a signed difference of clouds}\label{sec:est}

We use the first cloud twice, once to measure change and again to estimate the coefficient of a nonlinear elliptic equation. These two roles call for different norms. Define
\[
 D_N=(Q_N-P_N)/\tau,\qquad
 G_r(w)=\frac{r(S_w)\det DS_w-r}{\tau}.
\]
Here $r$ may be signed, and $G_r$ always has zero mass by substitution. At the true field, $\phaseE D_N=G_p(w)$. For zero-mass distributions write
\[
 \|g\|_{-1,K}^2=\sum_{k\in\phaseK_K}\frac{|\widehat g_k|^2}{4\pi^2|k|^2},
 \qquad \|g\|_{-1}^2=\lim_{K\to\infty}\|g\|_{-1,K}^2.
\]
By Parseval, the truncated norm is the supremum of $\langle g,\psi\rangle$ over real mean-zero trigonometric polynomials of bandwidth $K$ with $\|\nabla\psi\|_2\le1$.

Although the records are unlabelled, we can group the two empirical sums by their original pairs when computing a variance. Independence across particles gives
\begin{equation}\label{eq:noise}
 \phaseE\|D_N-G_p(w)\|_{-1,K}^2
  =\frac{1}{N\tau^2}\sum_{k\in\phaseK_K}
       \frac{\operatorname{Var}(e_k(Y)-e_k(X))}{4\pi^2|k|^2}
  \le \frac{C V_b(K)}{N\tau^2}.
\end{equation}
Indeed $|e_k(Y)-e_k(X)|\le\min\{2,2\pi|k|\mathrm d(X,Y)\}$, and $\operatorname{Var}Z=\phaseE|Z-\phaseE Z|^2$. This argument allows dependence between Fourier modes. Even with known $p$, replacing $P_N$ in the difference by its expectation would discard the covariance responsible for the gain at low frequencies.

\subsection{An exact elliptic identity}

\begin{lemma}\label{lem:ell}
Let $r$ be continuous with $0<\underline r\le r\le\overline r$. For $w,z\in\phaseW$ set $w_t=z+t(w-z)$ and $S_t=S_{w_t}$. For every $\psi\in H^1$,
\begin{align}
 \langle G_r(w)-G_r(z),\psi\rangle
 &=\int\nabla\psi^\top H_r(w,z)(w-z)\,dy,\label{eq:ell}\\
 H_r(w,z)&=\int_0^1 r(S_t)\operatorname{cof}(DS_t)\,dt,\nonumber\\
 \alpha I\preceq H_r(w,z)&\preceq\beta I,\qquad
 \alpha=\underline r(3/4)^{d-1},\quad\beta=\overline r(5/4)^{d-1}.\nonumber
\end{align}
\end{lemma}
\begin{proof}
Write $F_t=S_t^{-1}$. Differentiating $S_t(F_t(x))=x$ gives
$\partial_t F_t(x)=\tau DS_t(F_t(x))^{-1}(w-z)(F_t(x))$.
For smooth $\psi$, differentiate $\int\psi(F_t(x))r(x)\,dx$ and substitute $x=S_t(y)$. Since $DS_t$ is symmetric, the determinant times its inverse equals its cofactor matrix. Integrating in $t$ proves \eqref{eq:ell}. Each cofactor eigenvalue is a product of $d-1$ eigenvalues of $DS_t$. This gives the bounds and permits passage to $H^1$ by density.
\end{proof}

Testing with the potential of $w-z$ gives the lower bound in
\[
 \alpha\|w-z\|_2\le\|G_r(w)-G_r(z)\|_{-1}\le\beta\|w-z\|_2.
\]
The identity retains all orders in $\tau$. Linearizing at zero would give $-\nabla\cdot(rw)$. The exact identity lets us bound the inverse using only the range of the estimated source, without differentiating it.

\subsection{Estimating the source}

Fine-scale errors in the coefficient matter less than an $L^2$ bound suggests. For a mean-zero function define
\begin{equation}\label{eq:mixnorm}
 \|f\|_{\tau,*}^2=\sum_{k\ne0}\omega_k|\widehat f_k|^2,\qquad
 \omega_k=\min\{1,(\tau|k|)^{-2}\}.
\end{equation}

\begin{lemma}\label{lem:source}
Uniformly in $w\in\phaseW$, $\|G_f(w)\|_{-1}\le C\|f\|_{\tau,*}$ for every mean-zero $f\in L^2$.
\end{lemma}
\begin{proof}
Take smooth mean-zero $\psi$. The fundamental theorem of calculus gives
\[
 \langle G_f(w),\psi\rangle
 =\int_0^1\!\int f(x)\nabla\psi(x+t\tau v_w(x))\cdot v_w(x)\,dx\,dt .
\]
The interpolating maps are gradients of uniformly strongly convex functions, with Jacobian eigenvalues in $[4/5,4/3]$. A change of variables and Cauchy--Schwarz bound the integral by $C\|f\|_2\|\nabla\psi\|_2$. Alternatively, subtract the mean of $\psi\circ F_w-\psi$ before pairing with $f$. Duality and the chain rule give the bound
\[
 \tau^{-1}\|f\|_{-1}
   (\|\nabla(\psi\circ F_w)\|_2+\|\nabla\psi\|_2)
 \le C\tau^{-1}\|f\|_{-1}\|\nabla\psi\|_2.
\]
Split $f$ at $|k|=1/\tau$. The first estimate on low frequencies and the second on the rest give $C\|f\|_{\tau,*}\|\nabla\psi\|_2$ by Cauchy--Schwarz. Take the supremum over trigonometric tests.
\end{proof}

Let $\Pi_K$ retain $|k|_\infty\le K$, including zero. Project $\Pi_K P_N$ in \eqref{eq:mixnorm} onto the convex set of real trigonometric polynomials of bandwidth $K$, integral one and range in $[m/2,2M]$. Call the result $\widetilde p$. The constant density is feasible and the metric is definite on differences. We claim that
\begin{equation}\label{eq:sourceerr}
 \phaseE\|\widetilde p-p\|_{\tau,*}^2
 \le C\left(K^{-2s}+V_b(K)/A\right),\qquad K\ge1.
\end{equation}
Indeed, $\|p-\Pi_Kp\|_\infty\le CP K^{d/2-s}$ by Cauchy--Schwarz. Thus $\Pi_Kp$ is feasible for all sufficiently large $K$. Projection cannot increase the error about $\Pi_Kp$, each empirical coefficient has variance at most $1/N$, and
\[
 \omega_k\le\frac{2}{1+\tau^2|k|^2}
       \le\frac{2}{\tau^2(b^2+|k|^2)}
\]
because $\tau b\le1$. The squared tail contributes at most $P^2K^{-2s}$. For the remaining finitely many $K$, the range bounds suffice after increasing $C$. An $L^2$ estimate alone would cost $K^d/N$ and could exceed \eqref{eq:sourceerr} when $K\tau$ is large.

\subsection{Computation and statistical error}

Let $\mathcal H_K$ consist of gradients of real mean-zero trigonometric polynomials supported on $\phaseK_K$, with the $L^2(dx)$ inner product. Set $\mathcal B_K=\mathcal H_K\cap\phaseW$. Represent the residual by the unique $\mathcal A(z)\in\mathcal H_K$ satisfying
\[
 \langle\mathcal A(z),\nabla\psi\rangle_2=\langle G_{\widetilde p}(z)-D_N,\psi\rangle,
 \qquad \nabla\psi\in\mathcal H_K.
\]
Its norm equals the truncated negative norm of the residual. A noisy datum need not belong to $G_{\widetilde p}(\mathcal B_K)$. We therefore solve the variational inequality
\begin{equation}\label{eq:VI}
 \widehat w\in\mathcal B_K,\qquad
 \langle\mathcal A(\widehat w),z-\widehat w\rangle_2\ge0\quad(z\in\mathcal B_K),
 \qquad \widehat v=v_{\widehat w}.
\end{equation}

\begin{proposition}[Error after a finite number of steps]\label{prop:vi}
Use $\underline r=m/2,\overline r=2M$ in Lemma~\ref{lem:ell}. For $\lambda=2/(\alpha+\beta)$ and $\varrho=(\beta-\alpha)/(\beta+\alpha)$ the iteration
\begin{equation}\label{eq:iter}
 w^{j+1}=\operatorname{Proj}_{\mathcal B_K}[w^j-\lambda\mathcal A(w^j)]
\end{equation}
started in $\mathcal B_K$ contracts by at most $\varrho$ to the unique solution of \eqref{eq:VI}. If each evaluation of $\mathcal A$ has norm error at most $\eta$ and $w^0\in\mathcal B_K$, then
\begin{align}
 \|w^j-w\|_2\le {}&2R\varrho^j+\eta/\alpha+(1+\beta/\alpha)RK^{-s}\nonumber\\
 &+\alpha^{-1}\left(\|D_N-G_p(w)\|_{-1,K}+C\|\widetilde p-p\|_{\tau,*}\right).\label{eq:cert}
\end{align}
\end{proposition}
\begin{proof}
On each difference of iterates, \eqref{eq:ell} represents the residual difference by multiplication by $H_{\widetilde p}$ followed by orthogonal projection onto $\mathcal H_K$. The resulting operator on $\mathcal H_K$ is self-adjoint with spectrum in $[\alpha,\beta]$. Subtracting $\lambda$ times this operator from the identity gives norm at most $\varrho$. Projection is nonexpansive, and its fixed point condition is \eqref{eq:VI}. The contraction theorem proves existence and uniqueness. Iteration from zero also proves measurability by continuity of the finite steps. With evaluation error, $\|w^{j+1}-\widehat w\|_2\le\varrho\|w^j-\widehat w\|_2+\lambda\eta$. Iteration gives $2R\varrho^j+\lambda\eta/(1-\varrho)=2R\varrho^j+\eta/\alpha$.

The truncation $w_K=\Pi_K w$ is feasible by $H^s$ orthogonality. Testing \eqref{eq:VI} at $w_K$ and using strong monotonicity gives
\[
 \alpha\|\widehat w-w_K\|_2^2
 \le-\langle\mathcal A(w_K),\widehat w-w_K\rangle_2 .
\]
Insert $G_{\widetilde p}(w)$ and $G_p(w)$ in the residual at $w_K$. Lemma~\ref{lem:ell} bounds its norm by $\beta\|w_K-w\|_2+\|G_{\widetilde p-p}(w)\|_{-1}+\|D_N-G_p(w)\|_{-1,K}$. Divide by $\|\widehat w-w_K\|_2$ if nonzero, use the triangle inequality through $\widehat w,w_K$, and apply Lemma~\ref{lem:source} with $\|w_K-w\|_2\le RK^{-s}$.
\end{proof}

\begin{proof}[Upper bound in Theorem~\ref{thm:phase}]
Combine \eqref{eq:noise}, \eqref{eq:sourceerr} and \eqref{eq:cert} with Lemma~\ref{lem:chart}. At convergence with exact residuals,
\begin{equation}\label{eq:oracle}
 \phaseE\|\widehat v-v_w\|_{L^2(p)}^2\le C\{K^{-2s}+V_b(K)/A\}.
\end{equation}
When $K=K_\star\ge1$, $A<B_b(K+1)\le C B_b(K)$ and $V_b(K)\ge cK^d/(b^2+K^2)$. Hence $K^{-2s}\le C V_b(K)/A$. Both fields are bounded, and for $K_\star=0$ we use zero. On the separated class $\|v_w\|_{L^2(p)}\ge cr_0$ by \eqref{eq:equiv}. The same rates hold if $\eta$ and $\varrho^j$ are of order $K^{-s}$ or smaller.
\end{proof}

\paragraph{Implementation.}
A residual with coefficients $g_k$ has representative $2\pi i k g_k/(4\pi^2|k|^2)$ at each nonzero frequency. Projection onto $\mathcal B_K$ divides the coefficients by $1+\lambda_0(1+|k|^2)^s$. The multiplier is zero for a feasible input. Otherwise bisection determines the positive value that attains the radius. Inverting the fitted map by $y\leftarrow x+\tau\widehat w(y)$ from $y=x$ gives velocity error at most $4^{-l}\|\widehat w\|_\infty$ after $l$ steps.

One can also impose the source constraints on a finite grid. Enforce $\|r\|_2\le2M$ and $3m/4\le r\le3M/2$ at the grid nodes. Since $\|\partial_i r\|_\infty\le2\pi K(2K+1)^{d/2}\|r\|_2$, we can choose the mesh to limit variation to $m/4$ between a point and its nearest node. The resulting feasible set contains $\Pi_Kp$ for large $K$ and ensures the required range. Integrate $D_N$ exactly. For one-point quadrature of the remaining integral on cubes of side $\delta$, the residual error is at most $C\delta K^{2+d}/\tau$. Indeed a derivative of order $j$ of a bandwidth-$K$ polynomial costs at most $CK^{j+d/2}$ times its $L^2$ norm in supremum norm. The product rule in $G_r$ then bounds $\|\nabla G_r\|_\infty$ by $C(K^{1+d/2}/\tau+K^{2+d/2})$. For tests of bandwidth $K$, both $\psi$ and $\nabla\psi$ have supremum norm at most $CK^{d/2}$ when $\|\nabla\psi\|_2=1$ and $\psi$ is mean-zero. Bounding the variation of $\psi G_r$ on each cube proves the claim.

\section{A lower bound with particle labels}\label{sec:lb}

To show that the variance in \eqref{eq:noise} has the right frequency dependence, consider a uniform source and a statistician who observes every pair. Let $Z$ be a standard Gaussian vector independent of $X$. On the torus set
\begin{equation}\label{eq:brown}
 U=(X+b^{-1}Z)\bmod\mathbb Z^d,\qquad Y=F_w(U)\bmod\mathbb Z^d.
\end{equation}
Translation invariance makes $U$ uniform. If $\|w\|_\infty\le1$, then $\phaseE\,\mathrm d(X,Y)^2\le2d/b^2+2\tau^2$, so \eqref{eq:movement} holds. Let $g_b$ be the periodized density of $Z/b$. For the independent experiment take $U$ uniform independently of $X$ and replace $g_b$ by $1$. In either case the density of a labelled pair is
\begin{equation}\label{eq:joint}
 f_w(x,y)=J_w(y)g_b(S_w(y)-x),\qquad J_w=\det DS_w .
\end{equation}
This factorization separates information in the target density from information in the source conditional on the target. The first term sees a derivative of $w$. The second sees a translation of scale $\tau w$ against noise of scale $1/b$.

\begin{lemma}\label{lem:hell}
With $H^2(f,g)=\int(\sqrt f-\sqrt g)^2$,
\begin{equation}\label{eq:hell}
 H^2(f_w,f_z)\le C\tau^2\big(\|Dw-Dz\|_2^2+b^2\|w-z\|_2^2\big).
\end{equation}
For independent snapshots the bound holds with the second term omitted.
\end{lemma}
\begin{proof}
Insert $\sqrt{J_z(y)g_b(S_w(y)-x)}$ between the two square roots. The first squared difference integrates to $\|\sqrt{J_w}-\sqrt{J_z}\|_2^2$, bounded by $C\tau^2\|Dw-Dz\|_2^2$ since the square root of the determinant has bounded derivative on the common spectral interval. In the second term, integrate first in $x$ and use the bound on $J_z$. Wrapping a Gaussian cannot increase Hellinger distance, by Cauchy--Schwarz over the lattice translates. Before wrapping, the squared distance is
\[
 2-2\exp\{-b^2|S_w(y)-S_z(y)|^2/8\}
 \le b^2\tau^2|w(y)-z(y)|^2/4 .
\]
Under independence the conditional densities coincide.
\end{proof}

\subsection{Perturbing all resolvable frequencies}

Choose one representative of each pair $\{k,-k\}$ in $\phaseK_K$ to form $I_K$. For $k\in I_K$ and first coordinate vector $e^{(1)}$, put
\[
 u_k(y)=\sqrt2\,\frac{k}{|k|}\cos(2\pi k\cdot y),\qquad
 u_\circ(y)=\sqrt2\,e^{(1)}\sin(2\pi y_1).
\]
These periodic gradients are orthonormal in $L^2$, orthogonal in $H^s$ and satisfy $\|Du_k\|_2^2=4\pi^2|k|^2$. The extra sine keeps the denominator of the relative loss away from zero.

\begin{proof}[Lower bound in Theorem~\ref{thm:phase}]
For $K=K_\star\ge1$ and signs $\theta_k\in\{-1,1\}$ set
\begin{equation}\label{eq:family}
 w_\theta=r_0u_\circ+\sum_{k\in I_K}\theta_k c_k u_k,\qquad
 c_k=\frac{\epsilon_0}{\sqrt{A(b^2+|k|^2)}}.
\end{equation}
Counting shells and using $(b^2+K^2)/(b^2+j^2)\le(K/j)^2$ for $j\le K$ gives
\[
 \sum_{k\in I_K}(1+|k|^2)^s c_k^2
 \le\frac{C\epsilon_0^2}{A}\sum_{j=1}^K\frac{j^{2s+d-1}}{b^2+j^2}
 \le\frac{C'\epsilon_0^2}{A} B_b(K)\le C'\epsilon_0^2 .
\]
For small fixed $r_0,\epsilon_0>0$ we have $w_\theta\in\phaseW$, $\|w_\theta\|_\infty\le1$ by Sobolev embedding, and $\|w_\theta\|_2\ge r_0$.

Changing one sign changes $w_\theta$ by $\pm2c_k u_k$. By multiplicativity of Hellinger affinity, the squared distance for $N$ observations is at most $N$ times the one-pair bound \eqref{eq:hell}, hence at most $CN\tau^2 c_k^2(b^2+|k|^2)=C\epsilon_0^2$. Total variation is at most $H$, so choose $\epsilon_0$ to make it at most $1/2$. For any estimate choose a nearest $v_{w_{\widehat\theta}}$ in $L^2$ from the finite family, breaking ties in a fixed order. Lemma~\ref{lem:chart} gives
\[
 \|\widehat v-v_{w_\theta}\|_2^2
 \ge\tfrac14\|v_{w_{\widehat\theta}}-v_{w_\theta}\|_2^2
 \ge c\sum_{k\in I_K} c_k^2\mathbf1_{\{\widehat\theta_k\ne\theta_k\}}.
\]
Average over uniform signs. Conditional on all other signs, each error has probability at least $(1-1/2)/2=1/4$. The risk is therefore at least $c'\epsilon_0^2 V_b(K)/A$. Both upper and lower bounds on $\|v_{w_\theta}\|_2$ are fixed constants, so the relative loss has the same order. If $K_\star=0$, use a single cosine at $e^{(1)}$ with fixed amplitude $\epsilon_0$ in addition to $r_0u_\circ$. Now $A(1+b^2)<1$ controls the testing distance, giving constant risk.
\end{proof}

\subsection{The value of a label at a single frequency}

A local calculation explains why the labelled lower bound can be sharp. Use the wrapped Gaussian design \eqref{eq:brown} and $w=\theta u_k$ for $\theta$ in a neighbourhood of zero. All information and variances below are evaluated at zero. Let $\gamma=\exp(-2\pi^2|k|^2/b^2)$ and $\mathcal I_b=\int(\partial_1\log g_b)^2g_b$.

\begin{proposition}\label{prop:info}
The Fisher information per labelled pair and $\{N\operatorname{Var}(\widehat\theta)\}^{-1}$ for the locally unbiased statistic below are
\[
 I_{\rm pair}=\tau^2(4\pi^2|k|^2+\mathcal I_b),\qquad
 I_{\rm contrast}=\frac{4\pi^2\tau^2|k|^2}{1-\gamma^2}.
\]
Here $I_{\rm contrast}$ measures the precision of this statistic. The ratio $I_{\rm pair}/I_{\rm contrast}$ lies in $[1,2]$ and tends to one as $|k|/b$ tends to zero or infinity.
\end{proposition}
\begin{proof}
By \eqref{eq:joint} the score is $-\tau\operatorname{div}u_k(Y)-\tau u_k(Y)\cdot\nabla\log g_b(Y-X)$. At zero, $Y$ is uniform and independent of $Y-X$ modulo the lattice. The second term has conditional mean zero, and the translation information matrix is $\mathcal I_b I$ by product structure and symmetry. This gives $I_{\rm pair}$. Differentiating the wrapped Gaussian series expresses its score as the conditional mean of the unwrapped score, so $\mathcal I_b\le b^2$ by Jensen's inequality.

Put $\psi(y)=\sqrt2\sin(2\pi k\cdot y)$ and take
\[
 \widehat\theta=\frac{Q_N\psi-\gamma P_N\psi}{2\pi\tau|k|}.
\]
At zero the mean vanishes and its derivative is one since the density derivative is $-\tau\operatorname{div}u_k=2\pi\tau|k|\psi$. Also $\phaseE[\psi(Y)\mid X]=\gamma\psi(X)$, so the numerator has variance $(1-\gamma^2)/N$. The covariance of $\widehat\theta$ with the full sample score equals one by differentiation of the mean. Apply Cauchy--Schwarz for the lower bound on the ratio. For $t=4\pi^2|k|^2/b^2$ the upper bound is $(1+1/t)(1-e^{-t})\le2$, which tends to one at both ends.
\end{proof}

For a fixed finite half-lattice $I$, put $E_I=\operatorname{span}\{u_k:k\in I\}$ and suppose $p=1$ is known. Use $G_1$ in place of $G_{\widetilde p}$ in \eqref{eq:VI}, keep $D_N$ unchanged and restrict the iteration to $E_I\cap\phaseW$. The squared field risk is at most
\[
 C\left(\|w-\operatorname{Proj}_{E_I}w\|_2^2+\frac1A\sum_{k\in I}\frac{1}{b^2+|k|^2}\right).
\]
Indeed the projection remains feasible by Sobolev orthogonality, and each retained real mode costs at most its conjugate pair in \eqref{eq:noise}. For $w\in E_I\cap\phaseW$ the variance term is sharp provided $\sum_{k\in I}(1+|k|^2)^s/[A(b^2+|k|^2)]\le1$. Use just those signs in \eqref{eq:family} without the base sine. Thus for fixed bounded modes the root error scales as $1/(\tau b\sqrt N)$ once those modes are resolved.

\section{From observed displacements to instantaneous velocity}\label{sec:time}

Set $a=1$. We now ask how accurately an observer can recover a velocity at the start of a burst. Even infinitely many particles cannot determine what happened between observation times. A second snapshot at lag $2h$ helps because the secants at $h$ and $2h$ have the same domain.

\subsection{Expansion at a common source}

On a fixed time interval suppose the laws have densities and follow the flow of a $C^2$ field $v_t=\nabla\psi_t$ with mean-zero periodic potentials. Assume uniform bounds through order two in space and time, including mixed derivatives. Write $p$ for the density at time $t$, $\Phi_u$ for the flow from $t$ to $t+u$, and $T_u$ for the optimal map to the same endpoint, using a measurable minimizing lift. Absolute continuity gives an optimal map \cite{mccann}.

\begin{theorem}[Two-lag extrapolation]\label{thm:time}
For $a_t^{\rm mat}=\partial_t v_t+Dv_t\,v_t$ and sufficiently small $u>0$ within the interval,
\begin{equation}\label{eq:jet}
 V_u=\frac{T_u-\mathrm{Id}}u
   =v_t+\tfrac12 u\,a_t^{\rm mat}+r_u,\qquad
 \|r_u\|_{L^2(p)}\le C u^2 .
\end{equation}
If $\widehat V_h,\widehat V_{2h}$ have root mean squared errors $\sigma_h,\sigma_{2h}$ for their respective secants in $L^2(p)$, the error of $2\widehat V_h-\widehat V_{2h}$ for $v_t$ is at most $C h^2+2\sigma_h+\sigma_{2h}$. For the acceleration estimate $2(\widehat V_{2h}-\widehat V_h)/h$ it is at most $C h+2(\sigma_h+\sigma_{2h})/h$.
\end{theorem}
\begin{proof}
The flow has bounded third derivative in $u$, and its second derivative at zero is
$a_t^{\rm mat}=\nabla(\partial_t\psi_t+|v_t|^2/2)$ by symmetry of $Dv_t$. Hence
\[
 L_u(x)=x+u v_t(x)+\tfrac12u^2 a_t^{\rm mat}(x)=\nabla Q_u(x),\qquad
 \|\Phi_u-L_u\|_\infty\le C u^3,
\]
where $Q_u$ is quadratic plus periodic and $\tfrac12 I\preceq D^2Q_u\preceq\tfrac32 I$ for small $u$. Taylor's formula for $Q_u^*$ gives
\[
 |y-L_u(x)|^2/3\le Q_u(x)+Q_u^*(y)-x\cdot y\le |y-L_u(x)|^2.
\]
The middle term is the lifted quadratic cost minus two periodic functions, as in Lemma~\ref{lem:chart}. The integral of those functions is the same for $T_u$ and $\Phi_u$ because their marginals agree. Optimality bounds the integrated gap at $T_u$ by the one at $\Phi_u$. It follows that $\|T_u-L_u\|_{L^2(p)}\le C u^3$, even though the flow itself need not be optimal. Divide by $u$ and apply the triangle inequality at the two lags. The estimates may be dependent.
\end{proof}

For the velocity and acceleration estimates $U,B$ of Theorem~\ref{thm:time}, coupling to $\Phi_\Delta$ on the true initial law and using the same flow expansion for $\Delta$ in the interval gives
\begin{align}
 \big(\phaseE W_2^2((\mathrm{Id}+\Delta U+\tfrac12\Delta^2 B)_\#p,p_{t+\Delta})\big)^{1/2}
 &\le C(\Delta^3+\Delta h^2+\Delta^2 h)\nonumber\\
 &\quad+C(\Delta+\Delta^2/h)(\sigma_h+\sigma_{2h}).\label{eq:projective}
\end{align}
Thus a long extrapolation relative to the lag can amplify noise in the acceleration. For a fitted initial law $\widehat p$, if the applied map $\widehat T$ has a Lipschitz representative, add $(\phaseE[\mathrm{Lip}(\widehat T)^2 W_2^2(\widehat p,p)])^{1/2}$ by coupling the initial laws conditionally on the data. An $L^2(p)$ bound alone need not control evaluation on a singular $\widehat p$.

\subsection{The cost of observing only one or two lags}

Here we impose conditions directly on the secants, without requiring a smooth flow. Fix $0<t_0\le\tau_0$, $0<h\le t_0/2$ and $r\in\{1,2\}$. Let $p\in\mathcal P$ and suppose that for each $0<u\le t_0$ the map from $p$ has the form \eqref{eq:inverse} with $\tau=u$ and $w_u\in\phaseW$. For $r=1$ require $\|V_u-v\|_{L^2(p)}\le L u$. For $r=2$ require
\[
 \|V_u-v-u c\|_{L^2(p)}\le L u^2,\qquad \|c\|_{L^2(p)}\le L,
\]
where $L>0$ is fixed. We observe $N$ independent copies of a tuple at $0,h,\ldots,rh$, with identities erased. Each endpoint satisfies \eqref{eq:movement} relative to time zero with a common $1\le b\le1/(rh)$. Dependence between endpoints is otherwise unrestricted.

\begin{theorem}[Temporal and statistical error]\label{thm:temporal}
For $s>r+d/2$, the minimax squared error over this class is
\begin{equation}\label{eq:timemin}
 \inf_{\widehat U}\sup\phaseE\|\widehat U-v\|_{L^2(p)}^2
       \asymp h^{2r}+\phaseR(N h^2,b).
\end{equation}
The constants may also depend on $L,t_0$. The same holds for mutually independent clouds with $b=1$.
\end{theorem}
\begin{proof}
Estimate $V_h$ or $2V_h-V_{2h}$ by Section~\ref{sec:est}. At $2h$ the cutoff for $h$ suffices by \eqref{eq:oracle}, since the denominator in the variance term increases fourfold. At cutoff zero, $v$ is uniformly bounded by taking $u\downarrow0$. The deterministic error is at most $Lh$ for $r=1$. For $r=2$ the linear terms cancel, leaving at most $2Lh^2+L(2h)^2$. Minkowski gives the bound without independence across lags.

For the statistical lower bound keep $w_u=w$ fixed. For $\|w\|_{H^s}\le\delta\le1$ Sobolev embedding controls derivatives through order $r$ by $C\delta$. The identity $V_u(x)=w(x+uV_u(x))$ gives $\|V_u-w\|_\infty\le C\delta^2u$. For $r=2$ Taylor expansion gives $V_u=w+u Dw\,V_u+O(\delta^3 u^2)$, so $c=Dw\,w$ works by the first estimate. Take $\delta$ small for the given $L$ and scale the amplitudes in \eqref{eq:family} to lie in this ball, with $p=1$. The initial velocity is $w$. Generate each endpoint conditionally independently given $X$ by \eqref{eq:brown} at scale $jh$. The movement condition follows from $jhb\le1$. In the independent experiment, use fresh uniform inputs. Conditional squared Hellinger distances for products are bounded by the sum of the individual distances. The source is common, so integration in $X$ yields a bound for one tuple of $Ch^2\sum_{j=1}^r j^2(\|Dw-Dz\|_2^2+b^2\|w-z\|_2^2)$. For $N$ tuples multiply by $N$. Decreasing $\epsilon_0$ gives the same testing bound for $w$ itself, including the single-mode case.

For the time error compare the stationary uniform law with the inverse chart
\[
 w_u=\zeta\prod_{j=1}^r(u-jh)\,u_\circ .
\]
The two curves coincide at every observation time. Take $\zeta>0$ small so $\sup_u\|w_u\|_{H^s}\le R$. All mixed derivatives through order $r$ are $O(\zeta)$ uniformly in $h$. In the $j$th derivative of $V_u=w_u(x+uV_u)$ the only term on the right containing $V_u^{(j)}$ is $uDw_u V_u^{(j)}$ at the shifted point. Since $\|(I-uDw_u)^{-1}\|_{\rm op}\le4/3$, induction gives $\|V_u^{(j)}\|_\infty\le C\zeta$ through order $r$, including at zero. Taylor expansion at zero now verifies both restrictions for sufficiently small $\zeta$. The initial velocities differ by $\zeta(-1)^r r!h^r u_\circ$. Use the same uniform draw at all times in each tuple, or fresh uniform draws for independent clouds, under both alternatives. By the parallelogram identity one risk is at least a quarter of the squared separation. The larger of the two lower bounds dominates half their sum.
\end{proof}

For independent clouds in $d\ge3$, balancing the two terms in \eqref{eq:timemin} gives $h\asymp N^{-1/[2+r(2+(d-2)/s)]}$. For diffusive movement $b\asymp h^{-1/2}$ and $s\ge2r$, it gives $h\asymp N^{-1/[1+r(2+d/s)]}$. Both calculations concern a fixed observation schedule. A known generator or continuous path data would change the experiment.

\subsection{Choosing a lag from repeated bursts}

Even on a geodesic, two estimated secants can differ. Suppose a simulator provides $M_0$ i.i.d.\ repetitions at each lag $h_1<\cdots<h_J$. For the population quantities $u_j$ and single-burst estimates $Z_j$, suppose $\|u_j-v\|_2\le B_j$ and $\phaseE\|Z_j-u_j\|_2^2\le s_j^2$ with nondecreasing $B_j$ and known positive nonincreasing $s_j$. At each lag take the $M_0$ observed estimates as candidate centres. Choose $\widetilde Z_j$ minimizing the radius of a closed ball about the candidate containing a strict majority of these estimates, breaking ties by index. Consider the comparison rule \cite{lepski}
\begin{equation}\label{eq:lepski}
 t_j=6s_j,\qquad
 \widehat j=\max\{j:\|\widetilde Z_j-\widetilde Z_i\|_2\le4t_i\text{ for every }i<j\}.
\end{equation}

\begin{proposition}\label{prop:lag}
If $j_\circ=\max\{j:B_j\le t_j\}$ exists, then with probability at least $1-Je^{-M_0/8}$ the error $\|\widetilde Z_{\widehat j}-v\|_2$ is at most $6t_{j_\circ}$. If $t_j/t_{j+1}\le C_1$ for all adjacent indices, the bound is at most $6\max(1,C_1)\min_j(B_j+t_j)$.
\end{proposition}
\begin{proof}
Markov's inequality gives probability at least $3/4$ of error at most $2s_j$ in a repetition. Hoeffding's inequality and a union bound give a strict majority at every lag on the stated event. A good candidate has majority radius at most $4s_j$, and the chosen ball intersects the good set. Hence $\|\widetilde Z_j-u_j\|_2\le6s_j$. At $j_\circ$ each comparison is bounded by $t_i+B_i+B_{j_\circ}+t_{j_\circ}\le4t_i$. Thus $\widehat j\ge j_\circ$, and comparison with $j_\circ$ gives error at most $4t_{j_\circ}+t_{j_\circ}+B_{j_\circ}\le6t_{j_\circ}$. For $j\le j_\circ$ use $t_j\ge t_{j_\circ}$. For $j>j_\circ$ use $B_j\ge B_{j_\circ+1}>t_{j_\circ+1}\ge t_{j_\circ}/C_1$.
\end{proof}

\subsection{Dependence across particles}

The proof of \eqref{eq:noise} uses independent pairs. For short interacting bursts a coupling to independent copies suffices. Start from i.i.d.\ draws from $p\in\mathcal P$ and take independent Brownian motions independent of these draws in
\[
 dX_i^N(t)=\left[f(X_i^N(t))+\frac1N\sum_j H(X_i^N(t),X_j^N(t))\right]dt
                 +\sqrt{2D}\,dW_i(t),
\]
with bounded periodic Lipschitz $f,H$ and $D\ge0$. Let $\bar X_i$ use the same initial points and noises, replacing the average by $\int H(\bar X_i(t),y)\,\mu_t(dy)$ with $\mu_t$ the common law of the independent copies. Such a law is obtained by iteration on short intervals. For prescribed input paths of laws, synchronous coupling bounds the supremum $W_2$ distance of the outputs by $CTe^{CT}$ times that of the inputs on $[0,T]$, a contraction for small $T$.

\begin{proposition}\label{prop:interact}
Fix $0<h\le\tau_0$ and a deterministic integer cutoff $K\ge1$. If the map from $p$ to $\mu_h$ satisfies \eqref{eq:inverse} for some $w\in\phaseW$ at $\tau=h$, the estimator \eqref{eq:VI} using the interacting clouds has squared risk for the limiting secant at most
\[
 C\left(K^{-2s}+\frac{V_b(K)}{Nh^2}+\frac{K^d}{N}\right),
 \qquad b=h^{-1/2}\ \text{if }D>0,\quad b=h^{-1}\ \text{if }D=0.
\]
Here $C$ may also depend on $D$ and the bounds and Lipschitz constants of $f,H$. The last term is absorbed by the second when $Kh\le1$.
\end{proposition}
\begin{proof}
For common lifts let $e(t)=\max_i(\phaseE|X_i^N(t)-\bar X_i(t)|^2)^{1/2}$. Lipschitz continuity and Minkowski's inequality give
$e(t)\le C\int_0^t e(u)\,du+Ct/\sqrt N$.
Indeed, conditional on $\bar X_i$, the average at independent copies has variance $O(1/N)$ and bias $O(1/N)$ from the self term. Thus $e(h)\le Ch/\sqrt N$ by Gronwall. Independent copies have squared movement bounded by $C(h^2+Dh)$ and give the second term by \eqref{eq:noise}. The root mean squared change in the empirical target coefficient divided by $h$ is at most $2\pi|k|e(h)/h$. In the truncated negative norm its squared cost summed over frequencies is $CK^d/N$. The source is still independent, so \eqref{eq:cert} applies. For $Kh\le1$ we have $h^2(b^2+|k|^2)\le1+d$ on the retained band.
\end{proof}

\section{Convex potentials at the velocity scale}\label{ic:section}

When $W_2(\mu,\nu)=O(h)$, the identity already gives $O(h)$ map error, yet it predicts zero velocity. We build the identity into a convex potential so that its residual can be fitted at the velocity scale. We consider both compressing a fitted field into supporting planes and fitting a fixed dictionary directly to two clouds.

\subsection{Approximating the velocity by supporting planes}\label{ic:skip}

In Euclidean space take $\mu,\nu$ with finite second moments, $h>0$ and $1\le r\le d$. Whenever $v_h$ occurs, assume an optimal map $T_h$ from $\mu$ to $\nu$ exists and put $v_h=(T_h-\mathrm{Id})/h$. Write $q(x)=|x|^2/2$, let $U\in\mathbb R^{d\times r}$ have orthonormal columns, and put $z=U^\top x$. For convex $P:\mathbb R^r\to\mathbb R$ and $0\le hL<1$, define
\begin{equation}\label{ic:potential}
 \Phi_P(x)=q(x)-hLq(z)+hP(z),\qquad
 w_P(x)=U\{p(z)-Lz\},\qquad p(z)\in\partial P(z).
\end{equation}
Then $\Phi_P$ is $(1-hL)$-strongly convex and $x+hw_P(x)\in\partial\Phi_P(x)$. For any measurable square-integrable selection this map is optimal for its image law. Indeed $\Phi_P$ and its conjugate have affine lower bounds, and their sum on the graph equals the integrable inner product. Fenchel's inequality thus bounds the correlation under every competing coupling by the graph value. The subtraction allows contraction. For example, if $U=I_d$ and $v_h(x)=-cx$ with $0<hc<1$, take $L=c$ and $P=0$. With $L=0$ and a square-integrable selection, monotonicity gives $\mathbb E\langle p(X),X\rangle\ge0$ for centred $X$ by comparison with an independent copy. The squared velocity error would then be at least $c^2\mathbb E|X|^2$.

Given a differentiable $u$ on $\mathbb R^r$, suppose $f=u+Lq$ is convex with globally $K$-Lipschitz gradient, $K>0$. On a compact convex set $D$ supporting $U^\top X$, $X\sim\mu$, choose, for $\delta>0$, a maximal $\delta$-separated set $\{z_i\}_{i=1}^J$. Let $\ell_i$ be the tangent plane to $f$ at $z_i$. Put
\[
 P_0=\max_i\ell_i,\qquad P_\gamma=\gamma\log\sum_i\exp(\ell_i/\gamma)\quad(\gamma>0).
\]
Both are input convex neural networks (ICNNs) \cite{ic:amos,ic:mak,ic:mahan,ic:lse}. Starting at $\ell_1$, replace the current output $a$ by $\ell_i+\sigma_\gamma(a-\ell_i)$ for each successive plane, with $\sigma_0(t)=t_+$ or $\sigma_\gamma(t)=\gamma\log(1+e^{t/\gamma})$. This costs $O(Jr)$ affine coefficients beyond the projection and fixed quadratic terms.

\begin{theorem}[Velocity approximation]\label{ic:mesh}
For every $z\in D$ and $p(z)\in\partial P_0(z)$,
\begin{equation}\label{ic:hard}
 0\le f(z)-P_0(z)\le K\delta^2/2,\qquad |p(z)-\nabla f(z)|\le K\delta.
\end{equation}
If $f$ is also strongly convex on $D$, then for fixed $c>0$ and $\gamma=c\delta^2$,
\begin{equation}\label{ic:soft}
 |P_\gamma-f|\le C\delta^2,\qquad |\nabla P_\gamma-\nabla f|\le C\delta,\qquad
 0\preceq\nabla^2 P_\gamma\preceq C I_r\quad\text{on }D .
\end{equation}
For $P=P_0$ or $P_\gamma$ under the respective hypotheses, take measurable selections. Writing $b_U(u)=\|v_h-U\nabla u(U^\top\cdot)\|_{L^2(\mu)}$, we have
\[
 h^{-1}W_2((\mathrm{Id}+hw_P)_\#\mu,\nu)
 \le\|w_P-v_h\|_{L^2(\mu)}\le b_U(u)+C\delta .
\]
\end{theorem}
\begin{proof}
The gaps $d_i=f-\ell_i$ satisfy $0\le d_i(z)\le K|z-z_i|^2/2$. A nearest centre lies within $\delta$. Evaluating the upper quadratic of $d_i$ at $z-\nabla d_i(z)/K$ gives $|\nabla d_i(z)|^2\le2K d_i(z)$. The active slopes thus lie within $K\delta$ of $\nabla f(z)$, as does their convex hull $\partial P_0(z)$.

If the strong convexity constant is $a>0$, then $d_i(z)\ge a|z-z_i|^2/2$. The shell $j\delta\le|z-z_i|<(j+1)\delta$ contains at most $(2j+3)^r$ centres by packing disjoint balls of radius $\delta/2$. Hence for $k=0,1,2$,
\[
 \sum_i |z_i-z|^k e^{-d_i(z)/\gamma}
 \le \delta^k\sum_{j\ge0}(2j+3)^r(j+1)^k e^{-aj^2/(2c)}\le C\delta^k .
\]
The sum $Z$ at $k=0$ is at least $e^{-K/(2c)}$. Now $P_\gamma=f+\gamma\log Z$. Under the weights $e^{-d_i/\gamma}/Z$, its gradient is the mean of the slopes $\nabla f(z_i)$ and its Hessian is their covariance divided by $\gamma$. The first two moments about $\nabla f(z)$ give \eqref{ic:soft} with $C$ depending only on $r,a,K,c$. For the last claim use \eqref{ic:potential} and couple the two maps at $X$.
\end{proof}

The dimension $r$ enters through packing. For $D$ in a ball of radius $R_D>0$, $J\le(1+2R_D/\delta)^r$. A budget of $m\ge2^r$ planes thus permits $\delta=4R_Dm^{-1/r}$ and error at most $b_U(u)+O(m^{-1/r})$. The choice of $U$ affects a separate term \cite{ic:spike}. Put $Z=U^\top X$, $V=v_h(X)$ and $m(Z)=\mathbb E[U^\top V\mid Z]$. Two orthogonal projections give
\begin{equation}\label{ic:bias}
 b_U(u)^2=\mathbb E|(I-UU^\top)V|^2+\mathbb E|U^\top V-m(Z)|^2
          +\mathbb E|m(Z)-\nabla u(Z)|^2 .
\end{equation}
Even the last term can be unavoidable. Take $X=(Z_1,Z_2,Z_2+\xi)$ for $Z$ uniform on the unit square and $\xi$ independent, centred and square integrable. For $0<h<1$, $x+h\nabla(x_1x_3)$ is a convex gradient. Taking $v_h=\nabla(x_1x_3)$ gives $m(z)=(z_2,0)$ in the first two coordinates. Its distributional curl is $-1$, whereas every $L^2$ limit of gradients has zero distributional curl.

\subsection{The number of planes needed to retain statistical accuracy}\label{sec:bridge}

Return to the periodic experiment of Section~\ref{sec:phase}. Work on the representative cube $[0,1)^d$, with $U=I_d$ and $\tau$ in place of $h$ in \eqref{ic:potential}. The compressed field need not agree across opposite faces.

\begin{theorem}[Joint resolution]\label{thm:joint}
For each integer $J\ge1$, restrict measurable estimates of $v_w$ to $\widetilde v(x)=p_J(x)-Lx$, where $p_J$ selects a subgradient of a maximum of at most $J$ affine functions. The planes and $0\le L<1/\tau$ may depend on the observations. The minimax risk in \eqref{eq:minimax} is of order
\begin{equation}\label{eq:jointbudget}
 \phaseR(N\tau^2,b)+J^{-2/d}.
\end{equation}
The same order holds for squared relative risk of the lift $x+\tau\widetilde v(x)$ on the separated class of Theorem~\ref{thm:phase}, decreasing $r_0$ if needed. The log-sum-exp approximation also attains the upper bound in its own, smooth output class.
\end{theorem}
\begin{proof}
Let $\widehat w=\nabla\widehat u$ be the estimator of Section~\ref{sec:est} at $K_\star$, zero if $K_\star=0$. Put $Q=q-\tau\widehat u$ and $f=(Q^*-q)/\tau+Lq$. Then $\nabla f=v_{\widehat w}+Lx$ and
\[
 Dv_{\widehat w}(x)=(I-\tau A)^{-1}A,\qquad A=D\widehat w(F_{\widehat w}(x)).
\]
Since $\|A\|_{\rm op}\le C_{s,d}R$ and $\tau C_{s,d}R\le1/4$, we have $\|Dv_{\widehat w}\|_{\rm op}\le4C_{s,d}R/3$. Thus $L=2C_{s,d}R$ gives uniform positive curvature bounds for $f$ and $\tau L\le1/2$. Each tangent follows by solving $y=x+\tau\widehat w(y)$ and evaluating $Q^*(x)=x\cdot y-Q(y)$. Use a fixed mesh on the closed cube with $\delta\asymp J^{-1/d}$ and resolve ties by index. Add the uniform error from Theorem~\ref{ic:mesh} to the statistical bound for $v_{\widehat w}$ in root mean square. For $J<2^d$ use one zero plane and $L=0$.

For the converse, take a uniform source and a smooth cutoff of $\xi|y-y_0|^2/2$, unchanged on an interior ball about $y_0$ and zero near the boundary. Extend periodically and subtract its mean. For small fixed $\xi>0$ the gradient $w$ belongs to $\phaseW$ with $\|w\|_\infty\le1$. Pair $X$ with $F_w(X)$ to obey the movement bound, or sample independently in the independent experiment. Since $1-\tau\xi\ge3/4$, inversion on a smaller fixed ball $D_0$ gives
$v_w(x)=\xi(x-y_0)/(1-\tau\xi)$. Hence the distance between any two images under $v_w+L\,\mathrm{Id}$ is at least $\xi$ times the original distance. Off the null set of ties between distinct planes, $p_J$ takes at most $J$ values. The volume of points in $D_0$ with error below $t$ is at most $J\omega_d(t/\xi)^d$, with $\omega_d$ the unit ball volume. Choosing $t$ to make this bound $|D_0|/2$ proves the $J^{-2/d}$ lower bound. The maximum of this and the lower bound in Theorem~\ref{thm:phase} controls half their sum. The example has fixed positive $\|w\|_2$, so Lemma~\ref{lem:chart} also gives the relative claim.
\end{proof}

For example, when $1\le N\tau^2b^2$ and $N\tau^2\le b^{2s+d-2}$, the two errors balance at $J\asymp(N\tau^2 b^2)^{sd/(2s+d)}$. The lower bound counts planes for the specified quadratic skip. An unrestricted quadratic layer could represent the expanding patch exactly.

For the hard maximum, approximate $Q^*(x_i)$ by $x_i\cdot y-Q(y)$ and use slope $(y-x_i)/\tau+Lx_i$ at an approximate optimizer $y$. If its position error is at most $\tau e$, Taylor expansion at the exact maximizer bounds the error in $f(x_i)$ by $C\tau e^2$ and the slope error by $e$. On the cube each plane therefore changes by at most $C(e+\tau e^2)$. For $e\le\delta^2\le1$, any active approximate plane has exact gap $O(\delta^2)$ by comparison with the nearest tangent. Thus the gap inequality $|\nabla(f-\ell_i)|^2\le2K(f-\ell_i)$ gives $O(\delta)$ field error including the slope perturbation. The contraction for $y$ achieves $e\le\delta^2$ in $O(1+\log(1/\delta))$ iterations starting at $x_i$.

\begin{corollary}[Euler propagation]\label{cor:bridge}
Impose the smooth-flow hypotheses of Theorem~\ref{thm:time} uniformly. For each sufficiently small $h_j>0$ draw clouds with true laws $p_{t_j},p_{t_j+h_j}$ as in Theorem~\ref{thm:phase} at $a=1$ with parameters $(N_j,h_j,b_j)$. Write $\Delta_j=t_{j+1}-t_j>0$, $t_0=0$, $t_m=T$. Use deterministic schedules, common class bounds and the preceding $J_j$-plane construction on the representative cube. For any initial law $\nu_0$, set $\nu_{j+1}=(\mathrm{Id}+\Delta_j\widetilde v_j)_\#\nu_j$ modulo the lattice. Then $E_j=(\phaseE W_2^2(\nu_j,p_{t_j}))^{1/2}$ satisfies
\begin{equation}\label{eq:bridgeforecast}
 E_m\le C_T\left[E_0+\max_j\Delta_j+
 \sum_{j<m}\Delta_j\left(h_j+\sqrt{\phaseR(N_jh_j^2,b_j)}+J_j^{-1/d}\right)\right].
\end{equation}
\end{corollary}
\begin{proof}
Couple $\nu_j$ optimally to $p_{t_j}$ using nearest lifts. Replacing $\widetilde v_j$ by $v_{\widehat w_j}$ at the numerical position changes the update by at most $C\Delta_jJ_j^{-1/d}$. This periodic field has a bounded derivative, so moving its Euler update to the true position costs at most $(1+C\Delta_j)E_j$ in root mean square. At the true position the remaining root mean squared velocity errors are bounded by $C(\sqrt{\phaseR(N_jh_j^2,b_j)}+h_j+\Delta_j)$ by estimation, secant bias and flow expansion. Multiply those errors by $\Delta_j$ and iterate using $\prod_j(1+C\Delta_j)\le e^{CT}$. This argument allows dependence across bursts and jumps in the compressed field.
\end{proof}

The distinction between the source used to fit the map and the source advanced by the Euler step matters. A simulator restarted from $\nu_j$ might generate a different velocity. If the uniform Lipschitz and compression bounds persist and the root error about the true secant in $L^2(p_{t_j})$ rises by at most $L_0 E_j$, the proof still applies with $C$ increased by $L_0$ in the propagation factor.

\subsection{Fitting a fixed dictionary directly}\label{ic:family}

In Euclidean space take $P_\theta=\theta^\top g$ for fixed convex $C^2$ features $g=(g_1,\ldots,g_p)^\top$. Let $\Theta\subset\mathbb R^p$ be nonempty, compact and convex, with nonnegative coefficients on nonaffine features. Assume globally $\|Dg\|_{\rm op}\le G$, $\operatorname{Lip}(Dg)\le H$ and $0\preceq\nabla^2P_\theta\preceq J_g I$. Write $\Phi_\theta,w_\theta$ for \eqref{ic:potential} and $T_\theta=\nabla\Phi_\theta$. Then $\alpha I\preceq DT_\theta\preceq\beta I$ for $\alpha=1-hL>0$ and $\beta=1+hJ_g$. Strong convexity makes $T_\theta$ bijective by minimizing $\Phi_\theta(x)-x\cdot y$ for each $y$. Only the projected coordinates require inversion. Write $s_\theta=(\alpha\,\mathrm{Id}+hDg(\cdot)^\top\theta)^{-1}$, so $U^\top T_\theta^{-1}(y)=s_\theta(U^\top y)$. For laws with finite second moments minimize the normalized semidual
\begin{equation}\label{ic:objective}
 F_{\mu,\nu}(\theta)=h^{-2}\left[\int(\Phi_\theta-q)\,d\mu+\int(\Phi_\theta^*-q)\,d\nu\right]
 +\tfrac{\lambda}{2}|\theta|^2,\qquad\lambda\ge0 .
\end{equation}
If $\theta_*$ minimizes $F_{\mu,\nu}$ and $a_*=\|w_{\theta_*}-v_h\|_{L^2(\mu)}$, then
\begin{equation}\label{ic:oracle}
 a_*^2\le\inf_{\theta\in\Theta}\left\{\tfrac{\beta}{\alpha}\|w_\theta-v_h\|_{L^2(\mu)}^2
             +\beta\lambda|\theta|^2\right\}.
\end{equation}
Indeed $\nabla\Phi_\theta^*=T_\theta^{-1}$ has derivative with spectrum in $[1/\beta,1/\alpha]$. The Taylor remainder of $\Phi_\theta^*$ from $T_\theta(x)$ to $T_h(x)$ equals the Fenchel gap at $(x,T_h(x))$. It lies between $h^2|w_\theta-v_h|^2/(2\beta)$ and $h^2|w_\theta-v_h|^2/(2\alpha)$. The integrated gap is $h^2(F_{\mu,\nu}(\theta)-\lambda|\theta|^2/2)+W_2^2(\mu,\nu)/2$. Comparing objectives gives \eqref{ic:oracle}.

For $X\sim\mu$, $Y\sim\nu$, put $Z=U^\top X$, $Z'=U^\top Y$, $A_\theta=UDg(s_\theta(Z'))^\top$ and $H_\theta=DT_\theta(T_\theta^{-1}(Y))$. Differentiating the conjugate at its maximizer, then using $D_\theta T_\theta^{-1}(Y)=-h H_\theta^{-1}A_\theta$, gives
\begin{align}
 \nabla F_{\mu,\nu}(\theta)&=h^{-1}\mathbb E[g(Z)-g(s_\theta(Z'))]+\lambda\theta,\label{ic:grad}\\
 \nabla^2 F_{\mu,\nu}(\theta)&=\mathbb E[A_\theta^\top H_\theta^{-1}A_\theta]+\lambda I.\label{ic:hess}
\end{align}
Bounded feature Hessians preserve $DT_\theta\succeq(\alpha/2)I$ on a neighbourhood of $\Theta$. There the inverse grows at most linearly, so differentiation under both integrals is justified. With $B=\max_\Theta|\theta|$, let $\mathcal G_\nu=\mathbb E[Dg(Z')Dg(Z')^\top]$ and $D_\nu=h(L\|Z'\|_{L^2}+GB)/\alpha$. The Hessian eigenvalues lie in $[\kappa_\nu,\Lambda]$, where
\begin{equation}\label{ic:kappa}
 \kappa_\nu=\lambda+\beta^{-1}
  \big(\sqrt{\lambda_{\min}(\mathcal G_\nu)}-H D_\nu\big)_+^2,\qquad
 \Lambda=\lambda+G^2/\alpha .
\end{equation}
Compare $s_\theta$ at $Z'$ and $\alpha Z'+hDg(Z')^\top\theta$. Its $1/\alpha$-Lipschitz bound gives $\|s_\theta(Z')-Z'\|_{L^2}\le D_\nu$. For each unit vector $a$, replacing $A_\theta a$ by $UDg(Z')^\top a$ costs at most $H D_\nu$ in $L^2$. This proves the lower bound in \eqref{ic:hess}. The upper bound follows from $\|A_\theta\|_{\rm op}\le G$.

\subsection{Warm starts and sampling error}\label{ic:train}

For consecutive problems $F_j=F_{\mu_j,\nu_j}$ fix $h,L,U,g,\Theta,\lambda$. Denote the projected laws by $\mu_j^U,\nu_j^U$, and put $d_j=W_2(\mu_j^U,\mu_{j-1}^U)+\alpha^{-1}W_2(\nu_j^U,\nu_{j-1}^U)$. The relevant change for tracking the minimizers $\theta_j^*$ \cite{ic:sim} is $d_j/h$.

\begin{theorem}[Tracking]\label{ic:track}
Suppose all Hessians have a common lower bound $\kappa I$, $\kappa>0$. From $\theta^{(0)}\in\Theta$ use projected gradient descent on $F_j$ with gradient errors of norm at most $e$, step $0<\eta<2/\Lambda$ and $\rho=\max\{|1-\eta\kappa|,|1-\eta\Lambda|\}$. Then
\begin{equation}\label{ic:iter}
 |\theta_j^*-\theta_{j-1}^*|\le\frac{Gd_j}{\kappa h},\qquad
 |\theta^{(m)}-\theta_j^*|\le \rho^m|\theta^{(0)}-\theta_j^*|
                    +\eta e\,\frac{1-\rho^m}{1-\rho}.
\end{equation}
\end{theorem}
\begin{proof}
Couple the projected laws in \eqref{ic:grad} to bound $\sup_\Theta|\nabla F_j-\nabla F_{j-1}|$ by $Gd_j/h$. Adding the two constrained optimality inequalities and using strong monotonicity bounds the distance between minimizers by this quantity divided by $\kappa$. The mean Hessian along a segment has spectrum in $[\kappa,\Lambda]$, so an exact gradient step contracts by $\rho$. Projection is nonexpansive and the exact projected step fixes $\theta_j^*$. Summing the errors proves \eqref{ic:iter}.
\end{proof}

If $E_j=|\widehat\theta_j-\theta_j^*|$, reusing the last fit gives initial error at most $E_{j-1}+Gd_j/(\kappa h)$. Projecting $2\widehat\theta_{j-1}-\widehat\theta_{j-2}$ onto $\Theta$ gives instead
\begin{equation}\label{ic:predict}
 |\theta^{(0)}-\theta_j^*|\le2E_{j-1}+E_{j-2}+|\theta_j^*-2\theta_{j-1}^*+\theta_{j-2}^*|.
\end{equation}
An inverse residual bounded by $\xi$ gives position error at most $\xi/\alpha$, hence $e\le G\xi/(\alpha h)$ in \eqref{ic:grad}. For fixed $\eta,\kappa,\Lambda,\alpha,G$, $\xi=O(h\varepsilon)$ keeps this contribution to velocity error within $O(\varepsilon)$.

The factor $1/h$ in the tracking bound is sharp. Take $d=r=1$, $L=\lambda=0$, $g(z)=z$ and $\Theta=[-1,1]$. Translate a fixed target of mean zero by $-ha_j$ to obtain the source, $a_j\in\Theta$. The gradient is $\theta-a_j$ and $d_j=h|a_j-a_{j-1}|$. If $a_j=0$ and $a_{j-1}=1$, starting at zero solves the new problem exactly even as the cloud movement tends to zero.

\begin{theorem}[Unlabelled samples]\label{ic:sample}
For $N$ independent copies of a pair with marginals $\mu,\nu$, let $\widehat F$ use their empirical measures. Fix a population minimizer $\theta_*$ and require a measurable fit $\tilde\theta\in\Theta$ almost surely. On an event of probability at least $1-\epsilon_0$ suppose $\nabla^2\widehat F\succeq\kappa I$ throughout $\Theta$ and the fit lies within $D_{\rm opt}$ of an empirical minimizer, for constants $\kappa>0$, $D_{\rm opt}\ge0$. With $\zeta=g(Z)-g(s_{\theta_*}(Z'))$ and $\sigma_*^2=\mathbb E|\zeta-\mathbb E\zeta|^2$,
\begin{equation}\label{ic:sampleb}
 \left(\mathbb E\|w_{\tilde\theta}-v_h\|_{L^2(\mu)}^2\right)^{1/2}
 \le a_*+GD_{\rm opt}+\frac{G\sigma_*}{\kappa h\sqrt N}
     +G\operatorname{diam}(\Theta)\sqrt{\epsilon_0}.
\end{equation}
\end{theorem}
\begin{proof}
On the stated event the optimality argument above bounds the distance from the empirical minimizer to $\theta_*$ by
$|\nabla\widehat F(\theta_*)-\nabla F_{\mu,\nu}(\theta_*)|/\kappa
=|\sum_i(\zeta_i-\mathbb E\zeta)|/(Nh\kappa)$.
Separate permutations of the clouds preserve this sum. Independence across pairs gives $\mathbb E|\sum_i(\zeta_i-\mathbb E\zeta)|^2=N\sigma_*^2$ before conditioning. Bound parameter distances by $\operatorname{diam}(\Theta)$ on the exceptional event and apply Minkowski with $\|w_{\theta}-w_{\theta_*}\|_\infty\le G|\theta-\theta_*|$.
\end{proof}

Since $s_{\theta_*}(U^\top T_{\theta_*}(X))=Z$, we have $\sigma_*^2\le (G/\alpha)^2\mathbb E|U^\top(Y-T_{\theta_*}(X))|^2$. Thus the physical coupling affects sampling error even though fitting uses only marginal averages. For $\lambda>0$ the curvature bound holds deterministically with $\kappa=\lambda$.

\subsection{Learning the active directions}\label{ic:cost}

The dependence on $r$ in the mesh bound presumes that the projection is available. To see what learning the projection costs, take independent Gaussian samples of size $N$ from $\mathcal N(0,I_d)$ and $\mathcal N(hb,I_d)$, with $|b|\le A$. The source law is known and the velocity is the constant $b$.

\begin{proposition}[Translation in an unknown direction]\label{ic:translate}
The minimax squared $L^2(\mu)$ error is of order $\min\{A^2,k/(Nh^2)\}$, where $k=r$ if $b$ belongs to a known $r$-dimensional subspace, and $k=d$ if it belongs to an unknown line.
\end{proposition}
\begin{proof}
The union over lines is the ambient ball. In either case project the target mean onto the available space and divide by $h$, or use zero if its risk bound is smaller. Averaging an estimated field against $\mu$ gives a vector estimate with no larger risk. In the $k$ available coordinates choose independent uniform signs times $t=\min\{A/\sqrt k,1/(h\sqrt N)\}$. The best test for each sign thresholds its sample mean at zero and errs with probability at least $\mathbb P\{Z>1\}$ for $Z\sim\mathcal N(0,1)$. Each error costs at least $t^2$. Summing gives the lower bound.
\end{proof}

For an unknown set of $r$ coordinate axes, one can rank the distances $s_l=W_2(\mu_l,\nu_l)$ between coordinate marginals using their empirical versions $\widehat s_l$. Sorting each pair of samples costs $O(dN\log N)$ in total. A change in correlations alone can leave every $s_l$ zero, so marginal separation is essential.

\begin{theorem}[Coordinate screening]\label{ic:screen}
Suppose each snapshot contains $N$ independent draws and each coordinate law is a $K_0$-Lipschitz image of $\gamma=\mathcal N(0,1)$. Allow dependence across coordinates and between snapshots. Put $b_N=\mathbb E W_2(\widehat\gamma_N,\gamma)$ for the Gaussian empirical law. For $0<\xi<1$, with probability at least $1-\xi$,
\[
 \max_l|\widehat s_l-s_l|\le 2a_N,\qquad
 a_N=K_0\left(b_N+\pi\sqrt{\frac{\log(2d/\xi)}{2N}}\right).
\]
If all $r$ active scores exceed $4a_N$ and all inactive scores vanish, the largest $r$ empirical scores recover them on this event.
\end{theorem}
\begin{proof}
For a marginal generated by a map $f$, the distance $D$ from the empirical law of $f(Z_i)$ to $f_\#\gamma$ is $K_0/\sqrt N$-Lipschitz in the Gaussian vector $Z$ by matching equal indices. Its expectation is at most $K_0 b_N$. For an independent copy $Z'$ put $Z_t=Z'\cos t+Z\sin t$. The vectors $Z_t,\dot Z_t$ are independent standard Gaussians. By Jensen's inequality, first in $Z'$ and then along the arc,
\[
 \mathbb E e^{u(D(Z)-\mathbb E D(Z))}
 \le\frac2\pi\int_0^{\pi/2}\mathbb E
 e^{(\pi u/2)\langle\nabla D(Z_t),\dot Z_t\rangle}\,dt
 \le e^{\pi^2u^2K_0^2/(8N)} .
\]
Mollification preserves the Lipschitz bound and converges uniformly. For $K_0=0$ each $D$ vanishes. Otherwise the optimized upper tail at deviation $t>0$ is at most $e^{-2Nt^2/(\pi^2K_0^2)}$. Taking a union over the $2d$ marginals proves the claim by the triangle inequality.
\end{proof}

If an increasing map $x\mapsto x+h w_l(x)$ transports $\mu_l$ to $\nu_l$, it realizes the quantile coupling, so $s_l=h\|w_l\|_{L^2(\mu_l)}$. As $N\to\infty$, $b_N\asymp\sqrt{\log\log N/N}$ \cite{ic:bf}, so a sufficient velocity scale is $K_0 h^{-1}\sqrt{(\log\log N+\log(2d/\xi))/N}$. The $\log d$ term already arises for independent clouds with a single positive Gaussian translation $b=A e_j$. Under a uniform prior on $j$, the best selector chooses the largest target mean. Its success probability is $\mathbb P(Z_1+hA\sqrt N\ge\max_{2\le i\le d}Z_i)$ for independent standard normals. This tends to zero as $d\to\infty$ if $hA\sqrt N\le(1-\epsilon)\sqrt{2\log d}$ for fixed $0<\epsilon<1$, since $\max_{2\le i\le d} Z_i/\sqrt{2\log d}\to1$ in probability by the Gaussian tail bounds.

\section{Numerical tests of the transport estimators}\label{sec:inverseexp}

We first vary the coupling while keeping both marginal laws fixed. This isolates the effect of particle movement. We then vary the number of supporting planes, the initialization of the optimizer and the subspace available to the fit. All observations in these experiments are simulated. We report Monte Carlo uncertainty across independent replicates, using paired differences when two methods share data.

\subsection{An unknown source on the circle}

Take $\tau=h$. Consider $S_w(y)=y-hw(y)$ with
\begin{align*}
 p(x)&=1+0.32\cos(2\pi x),\\
 w(y)&=0.125\sin(2\pi y)+0.022\cos(4\pi y)+0.006\sin(8\pi y).
\end{align*}
Let $C(x)=x+0.32\sin(2\pi x)/(2\pi)$ be the source distribution function. Draw $U,U'$ uniform and $Z$ standard normal, all independent. Put $X=C^{-1}(U)$, and generate $Y=F_w(C^{-1}(U_*))$ modulo one, where
\[
 U_*=\begin{cases}
 U'&\text{independent},\\
 U+0.4\sqrt h\,Z\bmod 1&\text{diffusive},\\
 U+0.4hZ\bmod 1&\text{short movement}.
 \end{cases}
\]
Each design uses $N$ independent draws of the triple and gives a uniform $U_*$. The derivative of $C$ is at least $0.68$, so the inverse preserves the movement orders. We used eight Newton steps for $C^{-1}$ and twenty fixed point steps for $F_w$, then shuffled the targets. Each of 36 independent replicates used common random variates across designs, lags $h=2^{-6},\ldots,2^{-3}$ and nested sample sizes $N=1024,4096,16384$.

We used \eqref{eq:iter} with $s=3$, $R=0.48$ and $K=1,2,4,8$. The truth belongs to this ball since
$\|w\|_{H^3}^2=(8\cdot0.125^2+125\cdot0.022^2+4913\cdot0.006^2)/2<R^2$.
Throughout the ball, $\|Dz\|_\infty\le2\pi R(\sum_{k\ne0}k^2/(1+k^2)^3)^{1/2}<1.8$. To check, bound the positive tail beyond ten by $\int_{10}^\infty t^{-4}dt$. Thus $h\|Dz\|_\infty<1/4$. We projected the empirical source coefficients onto $2\sum_{k=1}^K|\widehat p_k|\le0.55$. This constraint contains the true truncation and ensures values in $[0.45,1.55]$. Since $Kh\le1$, the projection is Euclidean and uses a common soft threshold on the magnitudes. The bounds $0.45,1.55$ give step one in \eqref{eq:iter}. Starting at zero, we used 128 periodic quadrature nodes and stopped when the update had $L^2$ norm below $10^{-10}$ or after 60 steps.

\begin{figure}[tbp]
\centering
\includegraphics[width=.98\linewidth]{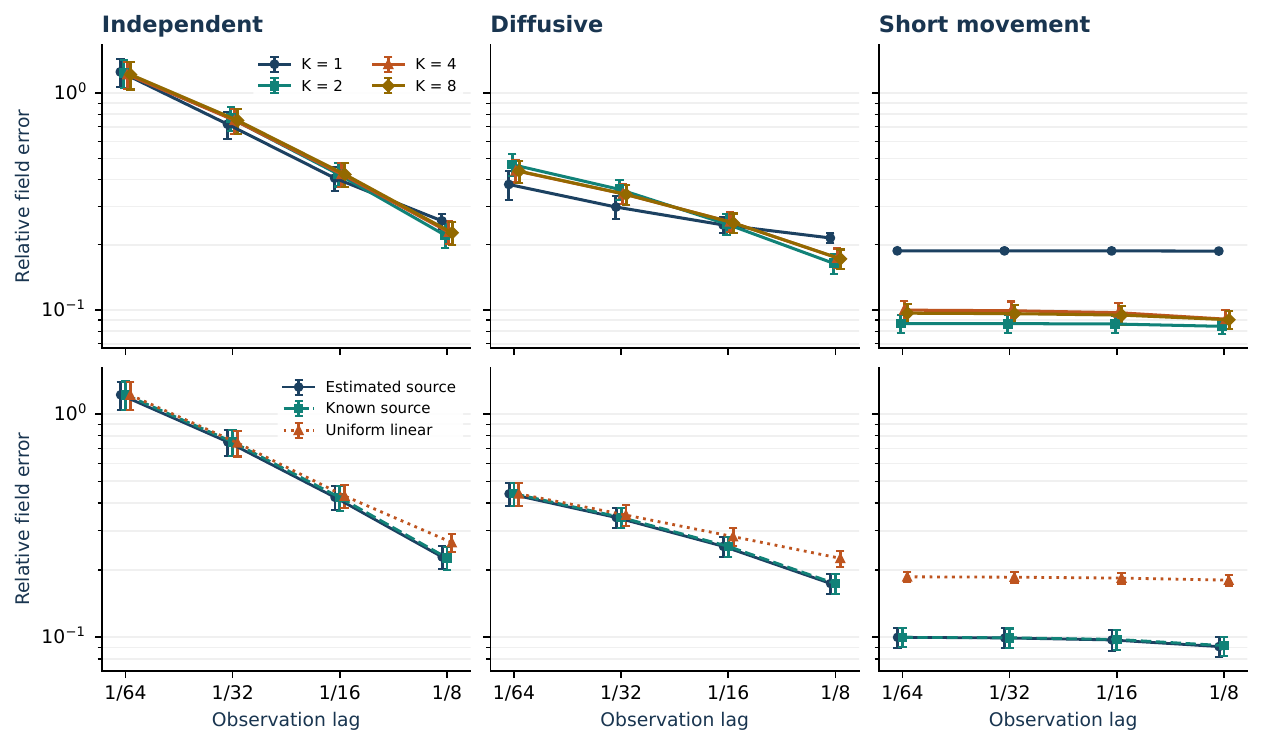}
\caption{Error $\|\widehat w-w\|_2/\|w\|_2$ with $N=16384$. The upper panels vary the bandwidth. The lower panels compare the two nonlinear fits with the uniform-source linearization at $K=4$. Bars extend $1.96$ standard errors on either side of the mean over 36 replicates. Predicting the identity gives error one.}
\label{fig:inverse}
\end{figure}

At $h=1/64$, $N=16384$ and $K=4$, the mean relative inverse errors were $1.220$, $0.439$ and $0.100$ in the three designs, with standard errors $0.091$, $0.026$ and $0.005$. Replacing the fitted density by the true $p$ in the operator, while retaining $D_N$, changed each mean by less than $0.001$. The uniform-source baseline, solving $-w'=\Pi_KD_N$ at mean zero and projecting onto $\mathcal B_K$, raised the short-movement error from $0.100$ to $0.187$. In that design $K=2$ gave the smallest mean error, $0.087$, even though the truth contains a fourth harmonic (Figure~\ref{fig:inverse}).

All 5,184 estimated-source fits stopped within 19 updates, averaging 10.79. Doubling the quadrature resolution for the first four replicates changed the fitted field by at most $2.83\times10^{-16}$ in $L^2$ over 576 checks. With independent clouds at $N=16384$ and $h=1/64$, $Nh^2=4$. Even the true-density fit did worse on average than the identity at every cutoff.

\begin{figure}[tbp]
\centering
\includegraphics[width=.94\linewidth]{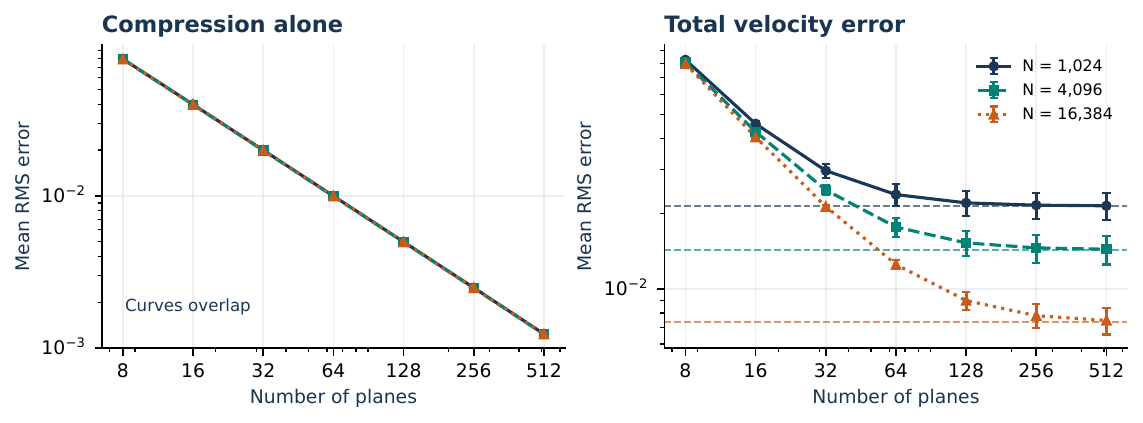}
\caption{Compression alone (left) and total velocity error (right). Each dashed horizontal line gives the error before compression for the corresponding sample size. Bars show $1.96$ standard errors of the replicate means.}
\label{fig:compress}
\end{figure}

\paragraph{Compressing the fitted map.}
In a separate 24-replicate experiment we used short movement, $h=1/16$ and $K=4$. We formed the upper envelope of $J$ midpoint tangents as in Theorem~\ref{thm:joint}. Here $L=2$ suffices since $a/(1-ha)\ge-1.8$ for $a=D\widehat w(y)$. If $\widehat w=\nabla\widehat u$ and $y_i=F_{\widehat w}(x_i)$, the tangent value and slope at $x_i$ are
\[
 f_i=\widehat u(y_i)-\frac{|y_i-x_i|^2}{2h}+\frac{Lx_i^2}{2},
 \qquad g_i=\frac{y_i-x_i}{h}+Lx_i .
\]
We used 14 fixed point steps for the fitted lift. We averaged root mean squared (RMS) forward velocity errors over replicates, evaluating each on 4,096 midpoints weighted by $p$. At $N=16384$, the RMS deviation from the fit fell from $0.0791$ with 8 planes to $0.00124$ with 512. Error against the true field fell from $0.0795$ to $0.00746$, close to the uncompressed error of $0.00735$. With only 1,024 particles, 64 planes already brought the total error to $0.02383$ against an uncompressed $0.02145$ (Figure~\ref{fig:compress}).

\subsection{Sampling noise across spatial frequencies}\label{sec:spectral}

For a known uniform source in two dimensions we can calculate the noise at each frequency. Draw $N$ independent pairs by taking $X$ uniform, $U=X+\sigma Z$ modulo one with independent $Z\sim\mathcal N(0,I_2)$ and $Y=T(U)$, where $T=\mathrm{Id}+hv$ and $v\in L^2(\mathbb T^2;\mathbb R^2)$. Alternatively use a fresh uniform $U$ for independence. The targets are shuffled. For $k\ne0$ put
\[
 m_k=\int e_k(T(x))\,dx,\qquad c_k=\int e_k(hv(x))\,dx,\qquad
 \gamma_k=\exp(-2\pi^2\sigma^2|k|^2),
\]
setting $\gamma_k=0$ under independence. For any deterministic $\lambda_{-k}=\overline{\lambda_k}$, $\widehat m_k=Q_N e_k-\lambda_k P_N e_k$ is unbiased for $m_k$. The choices $0,1,\gamma_k$ give the target alone, the empirical difference and the heat control. The last subtracts the Gaussian-smoothed source.

\begin{proposition}[Control by the source cloud]\label{sp:control}
For $V_k(\lambda)=N\operatorname{Var}(\widehat m_k)$,
\begin{align}
 V_k(\lambda)&=1-|m_k|^2-|\gamma_kc_k|^2+|\lambda_k-\gamma_kc_k|^2,\label{sp:variance}\\
 V_k(1)-V_k(\gamma)&=(1-\gamma_k)^2+
       2\gamma_k(1-\gamma_k)(1-\operatorname{Re}c_k)\ge0.\label{sp:gain}
\end{align}
If $\int v=0$, in particular for the gradient of a periodic potential, the excess variance $V_k(\gamma)-\min_\lambda V_k(\lambda)$ is at most $\gamma_k^2(2\pi^2 h^2|k|^2\|v\|_2^2)^2$.
\end{proposition}
\begin{proof}
The uniform variable $U$ is independent of $Z$ in the coupled experiment. Consequently $\phaseE[e_k(Y)\overline{e_k(X)}]=c_k\gamma_k$, an identity also valid under independence. Complete the square using $\phaseE e_k(X)=0$ and $|e_k(X)|=1$. Finally $\int v=0$ cancels the linear term in $c_k-1$, and $|e^{it}-1-it|\le t^2/2$ gives the last assertion.
\end{proof}

For an explicit test let $n_k=k/|k|$ and $v(x)=\sum_{i=1}^5 A_i n_{k_i}\cos(2\pi k_i\cdot x+\varphi_i)$, with
\[
\begin{array}{c@{\qquad}ccccc}
 i&1&2&3&4&5\\ \hline
 k_i&(1,0)&(0,1)&(1,1)&(2,-1)&(3,2)\\
 A_i&.25&.20&.12&.08&.04\\
 \varphi_i&.1&.9&1.7&-.6&2.3
\end{array}
\]
Here $\|v\|_2^2=0.06245$ and $\|hDv\|_{\infty,\mathrm{op}}\le2\pi h\sum_i A_i|k_i|<0.741$ even at $h=1/8$. The maps are therefore convex gradients. Define the shell contribution for the difference of clouds by
\[
 B_j=\sum_{|k|_\infty=j}\frac{2-2\gamma_k\operatorname{Re}c_k-|m_k|^2}{4\pi^2|k|^2}.
\]
For $D_N=(Q_N-P_N)/h$ this gives $Nh^2\phaseE\|D_N-\phaseE D_N\|_{-1,K}^2=\sum_{j\le K} B_j$. In the coupled design at $v=0$ and $j\sigma\ll1$, Taylor expansion over the $8j$ modes gives $jB_j=8j^2\sigma^2\{1+O(j^2\sigma^2)\}$. For our nonzero $v$ the change in $jB_j$ is $O(j^2h^2\|v\|_2^2)$ by the bound on $c_k-1$ and $|m_k|\le2\pi h|k|\|v\|_2$. The test map is a diffeomorphism, so its image law has a density and $m_k\to0$ by Riemann--Lebesgue. Also $\gamma_k\to0$ for fixed $\sigma>0$ or independent clouds. Summing the four edge Riemann sums gives
\[
 \lim_{j\to\infty} jB_j=\frac{4}{2\pi^2}\int_{-1}^1\frac{dt}{1+t^2}=\frac1\pi .
\]

\begin{figure}[tbp]
\centering
\includegraphics[width=.98\linewidth]{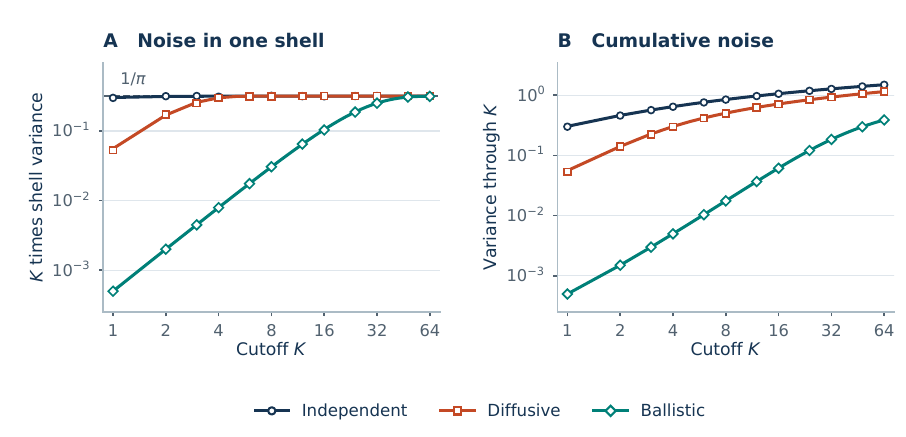}
\caption{Variance in two dimensions at $h=1/128$ with 256 particles. Lines give the shell prediction (left) and its cumulative sum (right). Markers show means over 512 independent replicates, with bars of $1.96$ standard errors. The same replicate supplies all frequencies. The ballistic design has $\sigma=h$.}
\label{sp:figshell}
\end{figure}

At $h=1/128$ and $N=256$ the distinction between the last shell and the accumulated error is particularly clear. We compared independent clouds, $\sigma=\sqrt h$ and $\sigma=h$ using 512 replicates and a $192^2$ quadrature grid for the population moments. At $K=64$ the measured $K B_K$ values rounded to $0.3179$, $0.3182$ and $0.3153$. Their cumulative values were $1.4889$, $1.1440$ and $0.3884$, with standard errors $0.0077$, $0.0025$ and $0.00056$, compared with predictions $1.4923$, $1.1479$ and $0.3883$ (Figure~\ref{sp:figshell}). Nearly all the gain from the shared source occurred at lower frequencies.

\subsection{Linearization and nonlinear inversion}

To separate approximation bias from sampling error we fit the forward displacement directly. For $I_K$ as in Section~\ref{sec:lb}, choose the sign with first nonzero coordinate positive and write
\[
 d_\xi(x)=\sqrt2\sum_{k\in I_K} n_k\{\xi_{k,c}\cos(2\pi k\cdot x)+\xi_{k,s}\sin(2\pi k\cdot x)\}.
\]
Then $\|d_\xi\|_2=|\xi|$ and the estimated velocity is $d_\xi/h$. With $\mathfrak r(z)=(\operatorname{Re}z,-\operatorname{Im}z)$ define the blocks
\[
 [\mathcal F_K(\xi)]_k=\mathfrak r\left(\frac{i\sqrt2}{2\pi|k|}\int e_k(x+d_\xi(x))\,dx\right),\qquad
 \widehat b_k=\mathfrak r\left(\frac{i\sqrt2}{2\pi|k|}\widehat m_k\right).
\]
The squared residual is exactly the squared truncated negative norm of the moment error. Orthogonality gives $\mathcal F_K(0)=0$ and $D\mathcal F_K(0)=I$. A Poisson inversion therefore sets $\xi=\widehat b$. The nonlinear fit seeks a root of $\mathcal F_K(\xi)=\widehat b$.

\begin{proposition}[Local stability of the moment fit]\label{sp:local}
Let $C_K^2=8\pi^2\sum_{k\in I_K}|k|^2$ and $0<r C_K<1$. If $hv=d_{\xi_*}$ with $|\xi_*|\le r$, any measurable least-squares minimizer $\widetilde\xi$ over that ball satisfies
\[
 \phaseE\|d_{\widetilde\xi}/h-v\|_2^2
 \le \frac{4}{(1-r C_K)^2Nh^2}\sum_{k\in\phaseK_K}\frac{V_k(\lambda)}{4\pi^2|k|^2}.
\]
\end{proposition}
\begin{proof}
Compactness and continuity give a measurable minimizer by the measurable maximum theorem. Differentiating under the integral gives
$[D\mathcal F_K(\xi)\eta]_k=\mathfrak r(\sqrt2\int e_k(x+d_\xi(x))\,n_k\cdot d_\eta(x)\,dx)$.
Subtracting the derivative at zero yields
\[
 |[(D\mathcal F_K(\xi)-I)\eta]_k|
 \le 2\pi\sqrt2|k|\int|d_\xi|\,|d_\eta|\,dx\le2\pi\sqrt2|k|\,|\xi|\,|\eta|.
\]
Sum squares and integrate along line segments to obtain the lower Lipschitz constant $1-r C_K$. Minimality bounds $|\mathcal F_K(\widetilde\xi)-\mathcal F_K(\xi_*)|$ by $2|\widehat b-\mathcal F_K(\xi_*)|$. Apply \eqref{sp:variance}, summing both signs of each frequency.
\end{proof}

The numerical solver also operates outside this sufficient local condition. To bound $\|Dd_\xi\|_{\infty,\mathrm{op}}$ we added
\[
 \frac{\sqrt2}{8M^2}\sum_{k\in I_K}(2\pi|k|)^3(\xi_{k,c}^2+\xi_{k,s}^2)^{1/2}
\]
to the largest derivative norm on an $M\times M$ grid, $M=40$. Call the sum $L_M(\xi)$. For any unit $z$, bilinear interpolation of $z^\top Dd_\xi z$ costs at most the sum of the two pure second-derivative suprema divided by $8M^2$. Each mode contributes at most its summand times $(n_k\cdot z)^2\le1$. We required $L_M\le0.9$ up to $10^{-11}$. Each component has zero mean along its coordinate circle, so averaging differences bounds its magnitude by $L_M/4$, ensuring a shortest lift.

The Poisson estimate and Newton start were $\widehat b$ scaled by $\min\{1,0.9/L_M(\widehat b)\}$, leaving zero unchanged. No rescaling was needed in these runs. We used $24^2$ quadrature nodes, a relative singular-value cutoff $10^{-10}$ and step lengths $\alpha=1,1/2,\ldots,2^{-11}$. We accepted the first step that passed the safeguard and reduced the residual norm by a fraction of at least $0.1\alpha$. We stopped when the residual fell below $10^{-11}$, the search failed or ten steps elapsed. Recomputing the final moments on $48^2$ nodes changed the vector by at most $2.95\times10^{-11}$. This checks quadrature sensitivity only. Proposition~\ref{sp:local} concerns a constrained continuum minimizer.

For $N=4096,32768$, four lags from $1/64$ to $1/8$ and the three designs above, we generated 48 independent cloud pairs per setting. Each pair served all three bandwidths $K=1,2,3$ and all three source weights. The loss is $\|d_\xi/h-v\|_2^2/\|v\|_2^2$, including omitted modes. With population moments evaluated on $96^2$ nodes and $K=3$ the Poisson loss rose from $0.000373$ at $h=1/64$ to $0.02328$ at $h=1/8$, whereas the nonlinear loss stayed below $10^{-14}$.

\begin{figure}[tbp]
\centering
\includegraphics[width=.96\linewidth]{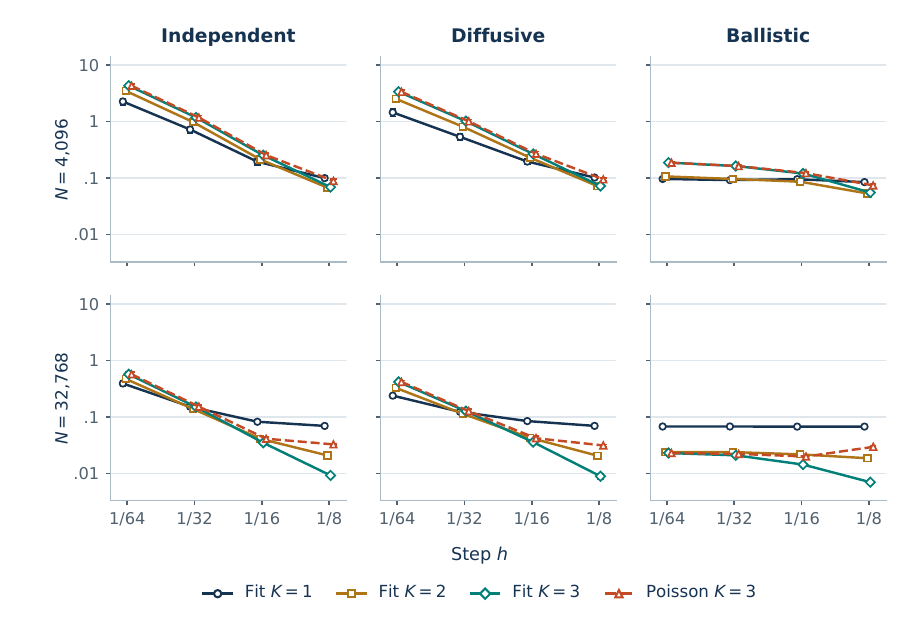}
\caption{Relative squared velocity loss for the forward fit using $\lambda_k=\gamma_k$. Each point averages 48 independent runs. Bars show $1.96$ standard errors of the mean. All panels use the same logarithmic scale. A zero field has loss one.}
\label{sp:figrisk}
\end{figure}

Sampling changes the comparison (Figure~\ref{sp:figrisk}). For $N=4096$, independent clouds and $K=3$, nonlinear inversion at $h=1/8$ reduced the mean loss from $0.0893$ to $0.0693$, a paired improvement of $0.0200$ with standard error $0.0015$. At $h=1/64$ the Poisson fit did better by $0.0193$ with standard error $0.0042$, but both losses exceeded four. In all 10,368 nonlinear fits the discrete residual fell below $10^{-11}$ in at most four updates. A small residual alone would have given no warning that zero velocity predicted better at the shortest lag.

\subsection{Reusing a previous fit}\label{wm:experiments}

We next trained the coefficients in \eqref{ic:objective} directly. For $t_j=-1.2+0.6(j-1)$, $1\le j\le5$, take $z=U^\top x$, $L=0$ and
\begin{align}
 g_j(s)&=\tfrac14\log(1+\exp(4(s-t_j)))-(s-t_j)/2,\nonumber\\
 \Phi_\theta(x)&=q(x)+h\sum_{i=1}^r\left[b_i z_i+\sum_{j=1}^5 a_{ij}g_j(z_i)\right],
 \qquad |b_i|\le1,\quad 0\le a_{ij}\le0.8 .\label{wm:potential}
\end{align}
Since $|g_j'|\le1/2$, the derivative bound for the concatenated features including the linear terms is $G=\sqrt{1+5/4}=1.5$. Each scalar map $R_i(s)=s+h(b_i+\sum_j a_{ij}g'_j(s))$ has $R_i'\ge1$. We used bracketed Newton inversion with residual tolerance $10^{-11}$, bracketing the inverse at $y$ by $y-hb_i\pm h\sum_j a_{ij}/2$.

Additivity lets us reduce the number of inverse evaluations from $Nr$ to $Br$ per gradient step. We sorted each target coordinate, replaced each block of $N/B$ observations by its mean, and kept the full source average. Let $D_i$ be the mean squared change of projected target coordinate $i$, and $F,F_B$ the full and compressed empirical objectives. In exact arithmetic,
\[
 \|\nabla F_B-\nabla F\|\le
 \frac{\sqrt5+64hG/(6\sqrt3)}{2h}\left(\sum_i D_i^2\right)^{1/2}.
\]
Indeed $|g_j''|\le1$ and $|g_j'''|\le16/(6\sqrt3)$ by differentiation of the logistic function. Write $S_i=R_i^{-1}$. Since $\sum_j a_{ij}\le4$, $|S_i'|\le1$ and $|S_i''|=|R_i''(S_i)|/(R_i'(S_i))^3\le64h/(6\sqrt3)$, the chain rule bounds the second derivative norm of $(\mathrm{Id},g_1,\ldots,g_5)\circ S_i$ by the displayed numerator. Taylor expansion about each block mean cancels the linear terms. Sum the squared remainder bounds in \eqref{ic:grad}.

\paragraph{Three sequences of fits.}
Take $U=I_2$, $N=1536$, $B=96$, $h=0.2$, $\lambda=0.035$. With $S$ a uniform sign and $A,C$ independent standard normals independent of $S$, let $P$ be the law of
$(0.71S+0.46A,\ 0.38S+0.24A+0.45C)$.
At stages $k=0,\ldots,11$, write $s=k/11$ and define $T_k=\nabla\Phi_{\theta(k)}$ by
\begin{align*}
 b(s)&=(0.28-0.12s,-0.25+0.14s),\qquad d(s)=(-0.64+1.10s,0.41-0.89s),\\
 a_{ij}(s)&=0.08+0.53\exp\{-(t_j-d_i(s))^2/(2\cdot0.47^2)\}.
\end{align*}
For the persistent design, draw independent clouds $Z_1,Z_2$ from $P$ once and use $T_k^{-1}(Z_1),Z_2$ at stage $k$. In the fresh design redraw $Z_1$ at every stage, keeping the same population problems. For successive snapshots start at $P_0=P$, set $P_{k+1}=(T_k)_\#P_k$ and sample one independent cloud per time. The target of one fit becomes the next source. From stage six onward add $(-0.61,0.53)$ to $b$ and reverse each row of $a$ in this last design.

\begin{table}[tbp]
\centering\small
\caption{Gradient evaluations to reach the tolerance and RMS test velocity error after four updates. Entries are means over ten independent paths after averaging stages 2--11 within each path. Parentheses give one standard error across paths. Changes in cost are paired against the identity start.}
\label{wm:tracktab}
\begin{tabular*}{.96\linewidth}{@{\extracolsep{\fill}}llrrr@{}}
\toprule
Data & Start & Calls & Paired change & Four-step error\\
\midrule
Persistent & Identity & 119.1 (4.2) & --- & 0.368 (0.016)\\
 & Previous & 36.2 (0.7) & $-82.8$ (4.0) & 0.204 (0.030)\\
 & Trend & 8.2 (0.3) & $-110.9$ (4.0) & 0.203 (0.030)\\
\addlinespace
Fresh & Identity & 114.5 (2.4) & --- & 0.355 (0.008)\\
 & Previous & 110.6 (1.7) & $-3.9$ (2.4) & 0.180 (0.011)\\
 & Trend & 132.2 (2.0) & $+17.7$ (2.9) & 0.194 (0.011)\\
\addlinespace
Successive & Identity & 123.0 (1.8) & --- & 0.409 (0.018)\\
 & Previous & 141.7 (2.2) & $+18.7$ (1.5) & 0.315 (0.020)\\
 & Trend & 158.5 (2.3) & $+35.5$ (2.4) & 0.336 (0.019)\\
\bottomrule
\end{tabular*}
\end{table}

We compared zero coefficients, the previous reference fit and the projected trend in \eqref{ic:predict}. A common history of bound-constrained L-BFGS fits \cite{wm:lbfgs} isolates the effect of initialization. Each reference fit had unit-step projected residual at most $10^{-5}$ in maximum norm. For projected gradient steps of length $\eta=1/(2.25+\lambda)$, we counted calls through the first check satisfying
\[
 \eta^{-1}\|\theta-\Pi_\Theta(\theta-\eta\nabla F_B(\theta))\|\le10^{-3}.
\]
Counts include the initial check and exclude reference solves and sorting. We continued to at least 16 updates for fixed-step comparisons. We evaluated velocity on 4,096 independent test points per stage, reusing the underlying random draws within a path.

Extrapolating the last two fits reduced mean calls from $119.1$ to $8.2$ with persistent draws but increased them from $114.5$ to $132.2$ when the source was resampled (Table~\ref{wm:tracktab}). These designs share the same population path. In \eqref{ic:predict}, the second difference of the empirical minimizers includes sampling noise. For successive snapshots the previous fit required 18.7 more calls than the identity on average, yet gave lower test error after four updates. Continuing to sixteen updates increased that error from $0.315$ to $0.360$. The median discrepancy between full and compressed gradients at the reference fit was $8.48\times10^{-4}$, comparable to the stopping tolerance. The stopping criterion therefore applies to the compressed objective only.

\subsection{Restricting the active coordinates}

Draw two independent standard Gaussian clouds of size $N$ in $\mathbb R^{12}$. Use the first as source and transform the second by $T=\nabla\Phi_\theta$ from \eqref{wm:potential} acting on the first two axes. Write $v=(T-\mathrm{Id})/h$. Set $h=0.25$, $B=128$, $\lambda=0.004$ and use the two rows of $(b,a)$
\[
 \begin{pmatrix}
 0.28&0.08&0.19&0.60&0.31&0.09\\
 -0.24&0.12&0.39&0.56&0.16&0.07
 \end{pmatrix}.
\]
For $N=128,512,2048,8192,32768$ we used the same reference solver. We used additivity to restrict the full fit to the known axes or to the two axes ranked highest by empirical marginal $W_2$ before compression. We also refitted on the tilted plane spanned by $u_i=\cos(\pi/6)e_i+\sin(\pi/6)e_{i+2}$, $i=1,2$. By \eqref{ic:bias}, the error here is at least $\|(I-UU^\top)v\|_{L^2}=\|v\|_{L^2}/2$. On the known axes we also matched means and standard deviations by affine maps or interpolated sorted empirical velocities linearly, holding endpoint values fixed outside the sample range.

\begin{figure}[tbp]
\centering
\includegraphics[width=.95\linewidth]{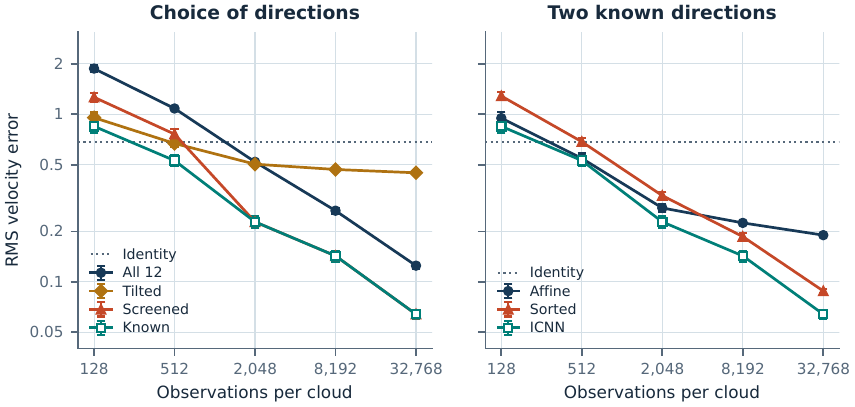}
\caption{Velocity estimation with two active axes in twelve dimensions. Means and standard errors use 20 independent replicates at each size, each with 16,384 test points. Left, the effect of the fitted subspace. Right, methods restricted to the true axes. The dotted line gives the mean error of the identity.}
\label{wm:spikefig}
\end{figure}

At $N=128$ the mean RMS error on the known axes was $0.848$ with standard error $0.071$, above the identity error of about $0.683$. Screening recovered the axes in one of 20 trials at this size, eight at $N=512$ and all 20 at each of the three largest sizes. At $N=32768$ the tilted and full fits had mean errors $0.448$ and $0.125$. On the correct axes the ICNN, affine and sorted fits had errors $0.0641$, $0.1900$ and $0.0881$, respectively, with standard errors $0.0038$, $0.0014$ and $0.0026$ (Figure~\ref{wm:spikefig}). The generating map belongs to the dictionary in this test. A fixed penalty and a fixed integration rule can still introduce bias.
\FloatBarrier

\section{Forecasting through fast fluctuations}\label{sl:slow}

On $[0,T]$ in $\mathbb R^d$ consider a slow diffusion $Z$ observed through an integrated stationary Ornstein--Uhlenbeck process,
\begin{equation}\label{sl:model}
 dZ_t=b_t(Z_t)\,dt+\sqrt{2D}\,dW_t,\qquad
 dY_t=-\varepsilon^{-1}Y_t\,dt+\sqrt{2/\varepsilon}\,dB_t,\qquad
 X_t=Z_t+\int_0^tY_r\,dr .
\end{equation}
Take $0<\varepsilon\le1$, $D\ge0$ and $\mathbb E|Z_0|^2<\infty$. The standard $d$-dimensional Brownian motions $W,B$, $Y_0\sim\mathcal N(0,I_d)$ and $Z_0$ are mutually independent. The deterministic drift acts on $Z_t$ and is continuous and uniformly Lipschitz in space. Denote the slow and observed laws by $\mu_t^0,\mu_t^\varepsilon$, their densities when they exist by $p_t,p_t^\varepsilon$, and convolution with $G_a=\mathcal N(0,aI_d)$ by $H_a$, with $G_0=\delta_0$. Integrating the covariance $e^{-|r-u|/\varepsilon}I_d$ over $[0,t]^2$ gives
\begin{equation}\label{sl:variance}
 \mu_t^\varepsilon=H_{a_t}\mu_t^0,\qquad
 a_t=2\varepsilon[t-\varepsilon(1-e^{-t/\varepsilon})],\qquad
 a'_t=2\varepsilon(1-e^{-t/\varepsilon}).
\end{equation}
This identity concerns one-time laws. The integrated noises at successive times are correlated. At fixed $t>0$ the root mean square displacement from $Z_t$ is $\sqrt{d a_t}$, of order $\sqrt{\varepsilon}$.

\subsection{The initial layer in the transport velocity}\label{sl:latent}

For a positive density $p$, let $\Pi_p$ project in $L^2(p)$ onto the closure of gradients of smooth, compactly supported functions. Two $L^2(p)$ velocities yield the same $\partial_t p=-\nabla\cdot(pu)$ precisely when their difference annihilates every test gradient. The density and its time derivative thus determine the minimum-norm velocity $\Pi_pu$ \cite{sl:ag}. For the slow process, Fokker--Planck gives $u=b-D\nabla\log p$ \cite{sl:song}. For instance, the drifts $-Dx$ and $-Dx+Jx$, $J^\top=-J$, both preserve the standard Gaussian. Its marginals reveal nothing about $J$.

In this subsection let $b$ be a gradient with bounded spatial derivatives of orders $1$--$4$. Assume $\partial_t b$ has at most linear growth and bounded first and second spatial derivatives. Assume the slow density $p$ is a positive classical solution with $|\partial_x^\gamma p|\le Cp$ for $1\le|\gamma|\le5$. We take these bounds uniformly, with continuous derivatives and the differentiated density equation valid through spatial order three. Set $g_t=\nabla\log p_t$, $v_{0,t}=b_t-Dg_t$ and
\begin{equation}\label{sl:fields}
 C_t=t\left[\Delta_x b_t+2(\nabla b_t)g_t
    -D\nabla\left(\frac{\Delta_x p_t}{p_t}\right)\right]-g_t,\qquad
 w_t^\varepsilon=v_{0,t}+\varepsilon C_t+\varepsilon e^{-t/\varepsilon}g_t .
\end{equation}

\begin{theorem}[Density, velocity and Euler error]\label{sl:affine}
Uniformly on $[0,T]$, the observed density and its minimum-norm velocity satisfy
\begin{equation}\label{sl:tangent}
 p_t^\varepsilon=p_t+\varepsilon t\Delta_xp_t+O(\varepsilon^2 p_t),\qquad
 v_t^\varepsilon=v_{0,t}+\varepsilon\Pi_{p_t} C_t+
 \varepsilon e^{-t/\varepsilon}g_t+O_{L^2(p_t)}(\varepsilon^2).
\end{equation}
The density remainder is pointwise. For small $0<h\le T-t$, let $T_{t,h}^\varepsilon$ be the quadratic optimal map from $\mu_t^\varepsilon$ to $\mu_{t+h}^\varepsilon$. The secant $(T_{t,h}^\varepsilon-\mathrm{Id})/h$ differs from $v_{0,t}$ in $L^2(\mu_t^\varepsilon)$ by at most $C(h+\varepsilon)$. On a partition from zero to $t_m\le T$ with steps $\Delta_j$ and mesh $\delta$, put $\nu_{j+1}=(\mathrm{Id}+\Delta_j\widehat w_j)_\#\nu_j$ with $\nu_0$ of finite second moment and measurable $\widehat w_j\in L^2(\nu_j)$. Then
\begin{equation}\label{sl:posbound}
 W_2(\nu_m,\mu_{t_m}^\varepsilon)\le C_T\left[W_2(\nu_0,\mu_0^\varepsilon)+\delta+\varepsilon^2+
 \sum_{j<m}\Delta_j\|\widehat w_j-w_{t_j}^\varepsilon\|_{L^2(\nu_j)}\right].
\end{equation}
\end{theorem}

\begin{proof}
Write $a=a_t$. Testing \eqref{sl:variance} against smooth compactly supported functions, using $\partial_aH_a=\Delta_x H_a/2$ (from the right at zero) and the slow equation, gives a flux velocity
\[
 u^\varepsilon=\frac{H_a(pb)}{H_a p}-(D+a'_t/2)\nabla\log H_a p .
\]
The bounded score gives $e^{-K|z|}\le p(x+z)/p(x)\le e^{K|z|}$, hence $H_a p\asymp p$. For $z\sim G_a$, expand $p(x+z)$, $\nabla p(x+z)$ and $(b(x+z)-b(x))p(x+z)$ to degree three. Odd terms integrate to zero. Each expected remainder is bounded by $Cp(x)\mathbb E[|z|^4(1+|z|)e^{K|z|}]=O(a^2p(x))$. This proves the density expansion and gives
\[
 \nabla\log H_ap=g+\tfrac a2\nabla(\Delta_xp/p)+O(a^2),\qquad
 \frac{H_a(pb)}{H_ap}=b+\tfrac a2[\Delta_x b+2(\nabla b)g]+O(a^2).
\]
Since $a\le 2T\varepsilon$ and $|a/2-\varepsilon t|\le\varepsilon^2$, $u^\varepsilon=w^\varepsilon+O(\varepsilon^2)$ uniformly. To project, let $r=p^\varepsilon/p$ and $d_f=(\Pi_{p^\varepsilon}-\Pi_p)f$. The gradient closures agree by norm equivalence. Orthogonality in the two metrics gives
\[
 \|d_f\|_{L^2(p^\varepsilon)}^2=\int (r-1)(f-\Pi_p f)\cdot d_f\,p\,dx .
\]
Since $\|r-1\|_\infty=O(\varepsilon)$, the projections differ by $O(\varepsilon)$ in operator norm. Both fix $v_0$ and $g$. Indeed, cutting off a potential of quadratic growth on $R<|x|<2R$ costs a gradient bounded by $C(1+|x|)$ on the annulus, negligible by the second moment bound. Mollification finishes the approximation. Applying the projection estimate to $\varepsilon C_t$ with $C_t$ uniformly bounded proves \eqref{sl:tangent}.

Both $u^\varepsilon$ and $w^\varepsilon$ are uniformly Lipschitz in space. For the quotient in $u^\varepsilon$, subtract $b(x)$ and differentiate the centred numerator above, bounded together with its derivative by $Cp(x)$. The fields and $\partial_t w^\varepsilon$ grow at most linearly by differentiating $\partial_t\log p=-\nabla\cdot b-b\cdot g+D\Delta_xp/p$ through spatial order three and using $|\partial_t(\varepsilon e^{-t/\varepsilon})|\le1$. The flow $\Phi$ of $u^\varepsilon$ transports the observed laws, as follows by testing the continuity equation along backward characteristics. Over time $h$ it moves $x$ by at most $Ch(1+|x|)$. Integrating the velocity error along the flow gives
\[
 |\Phi_{t,t+h}(x)-x-hw_t^\varepsilon(x)|\le C h\varepsilon^2+Ch^2(1+|x|).
\]
Second moments are uniformly bounded by linear growth and \eqref{sl:variance}. Couple the two inputs optimally and apply the fitted step and the flow, respectively. With $d_j=W_2(\nu_j,\mu_{t_j}^\varepsilon)$ and $\eta_j$ the fit residual in \eqref{sl:posbound}, the Lipschitz bound on $w^\varepsilon$ gives
\[
 d_{j+1}\le(1+C\Delta_j)d_j+\Delta_j\eta_j+C\Delta_j(\Delta_j+\varepsilon^2).
\]
Iteration and $\sum_j\Delta_j^2\le T\delta$ prove \eqref{sl:posbound}.

Finally take $\nabla F=\mathrm{Id}+h v_{0,t}$. For small $h$, $\tfrac12 I\preceq\nabla^2 F\preceq\tfrac32 I$, so Taylor expansion of $F^*$ gives $F(x)+F^*(y)-x\cdot y\asymp|y-\nabla F(x)|^2$. With marginals fixed, the optimal map minimizes the expected left side. Comparing with $\Phi_{t,t+h}$ and using $w_t^\varepsilon-v_{0,t}=O(\varepsilon)$ proves the secant bound after division by $h$.
\end{proof}

At $t=0$, the exponential term cancels the contribution from $C_0=-g_0$. At $t=c\varepsilon$ for fixed $c>0$ it has $L^2(p_t)$ norm of order $\varepsilon$, since $g_0$ is nonzero on some ball and $p_t,g_t$ are continuous. Projection also has a concrete effect. The skew part of $\nabla[(\nabla b)g]$ is half the commutator of $\nabla b$ and $\nabla^2\log p$. When these matrices fail to commute, $C_t$ need not be a gradient. The update \eqref{sl:posbound} uses the unprojected flux and requires the slow model and density derivatives.

\begin{corollary}[Relative error on rare sets]\label{sl:positive}
Assume in addition that $b,\partial_t b$ are bounded. Extend the spatial derivative assumptions on $b,\partial_t b,p$ through orders five, three and six, respectively, and the differentiated equation through order four. Start from $\nu_0=\mu_0^\varepsilon$ and use $\widehat w_j=w^\varepsilon_{t_j}$. For small $\delta$, over Borel sets $A$,
\begin{equation}\label{sl:allsets}
 \sup_{A:\,\mu^\varepsilon_{t_m}(A)>0}
 \left|\log\frac{\nu_m(A)}{\mu^\varepsilon_{t_m}(A)}\right|
 \le C_T(\delta+\varepsilon^2).
\end{equation}
\end{corollary}
\begin{proof}
Apply the degree-three Gaussian expansion also to the first derivatives of $p,\nabla p,pb$. The fourth-order Taylor remainders are still $O(a^2p)$ by the strengthened bounds. Dividing by $H_a p\ge cp$ gives $\|u^\varepsilon-w^\varepsilon\|_{C_b^1}=O(\varepsilon^2)$. The differentiated slow equation gives uniform bounds on $\|w^\varepsilon\|_{C_b^2}$ and $\|\partial_t w^\varepsilon\|_{C_b^1}$. On the line $x_r=x+r w^\varepsilon_t(x)$ the continuity equation yields
\[
 \frac{d}{dr}\log p_{t+r}^\varepsilon(x_r)
 =-\nabla\cdot u^\varepsilon_{t+r}(x_r)
 +[w^\varepsilon_t(x)-u^\varepsilon_{t+r}(x_r)]\cdot\nabla\log p_{t+r}^\varepsilon(x_r)
 =-\nabla\cdot w^\varepsilon_t(x)+O(r+\varepsilon^2).
\]
Here $|\nabla p|\le Cp$ also bounds the convolved score. For $\Delta\|\nabla w_t^\varepsilon\|_\infty<1/2$, $x\mapsto x_\Delta$ has a global inverse by contraction, with log Jacobian $\Delta\nabla\cdot w^\varepsilon_t(x)+O(\Delta^2)$. The divergence terms cancel in the change of variables. Each step therefore adds at most $C\Delta(\Delta+\varepsilon^2)$ to the supremum norm of the log density ratio. Summing and integrating over $A$ proves \eqref{sl:allsets}.
\end{proof}

Finite empirical clouds cannot satisfy this bound against a positive density. The bounded-score assumption excludes Gaussian laws. An admissible example is $b=D=0$ and $p_0\propto(1+|x|^2)^{-(d+3)/2}$.

\subsection{Accounting for the variance already present}\label{sl:affsec}

For $b_r(z)=\beta_r z+c_r$ with bounded continuous scalar $\beta$ and vector $c$, we can drop the density assumptions and allow any initial law with finite second moment. For $s>t$, put $M_{r,s}=\exp(\int_r^s\beta_\ell\,d\ell)$, $M=M_{t,s}$, $F(x)=Mx+\int_t^sM_{r,s}c_r\,dr$ and $B=2D\int_t^sM_{r,s}^2\,dr$.

\begin{theorem}[Residual variance]\label{sl:step}
For $\lambda=F_\#\mu_t^\varepsilon$, define
\begin{equation}\label{sl:q}
 q=B+a_s-M^2a_t,\qquad q_1=B+2\varepsilon(s-M^2t).
\end{equation}
If $q\ge0$, then $\mu_s^\varepsilon=G_q*\lambda$. If $q<0$, then $\lambda=G_{-q}*\mu_s^\varepsilon$ and no independent additive noise can match the target covariance. Starting from $\mu_0^\varepsilon$, repeated affine updates with independent $G_{q_1}$ noise, whenever all increments are nonnegative, produce $G_{r_s}*\mu_s^\varepsilon$ at each endpoint, where $r_s=2\varepsilon^2(1-e^{-s/\varepsilon})$.
\end{theorem}
\begin{proof}
Solving the linear equation gives $\mu_s^0=G_B*(F_\#\mu_t^0)$. The transformed observation and target are convolutions of $F_\#\mu_t^0$ with Gaussian variances $M^2a_t$ and $B+a_s$. Their difference gives \eqref{sl:q}. Independent noise adds a positive semidefinite covariance. For the last claim, $M^2(2\varepsilon t)+q_1=B+2\varepsilon s$, so induction gives $G_{2\varepsilon s}*\mu_s^0$ at every endpoint, and $2\varepsilon s=a_s+r_s$.
\end{proof}

For $a>0$ and slow density $p$, differentiating the Gaussian kernel gives $H_a(p\,\mathrm{Id})/H_ap=x+a\nabla\log H_ap$ \cite{sl:efron}. For $t>0$ the observed flux velocity thus reduces to $\beta_t x+c_t+(\beta_t a_t-D-a'_t/2)\nabla\log p_t^\varepsilon$. The sign of the score coefficient can change, as can the sign of the variance increment. When $\beta\le0$, $M\le1$ and $q\ge0$. For $D=0$ and $M^2>s/t$ at fixed $s>t>0$, the transformed cloud is too diffuse for all small $\varepsilon$. A score step can contract it.

\begin{proposition}[A step for either sign]\label{sl:signed}
Along $G_\theta*(F_\#\mu_t^0)$ between $\theta_0=M^2a_t$ and $\theta_1=B+a_s$, suppose the densities are positive classical heat solutions with $C^1$ scores $g_\theta$ uniformly Lipschitz in space, with $g_\theta$ and $\partial_\theta g_\theta$ of uniformly at most linear growth. For measurable $\widehat g\in L^2(\lambda)$,
\[
 W_2\big((\mathrm{Id}-\tfrac q2\widehat g)_\#\lambda,\mu_s^\varepsilon\big)
 \le C q^2+\tfrac{|q|}{2}\|\widehat g-g_{\theta_0}\|_{L^2(\lambda)}.
\]
\end{proposition}
\begin{proof}
The heat equation in variance has velocity $-g_\theta/2$. Its flow transports the given laws in either direction by the same characteristic argument as above. From $z_{\theta_0}=x$, linear growth gives $|z_\theta-x|\le C|\theta-\theta_0|(1+|x|)$. Thus $|g_\theta(z_\theta)-g_{\theta_0}(x)|$ has the same bound by the Lipschitz and time derivative assumptions. Integration gives a remainder $Cq^2(1+|x|)$, of order $q^2$ in $L^2(\lambda)$. Coupling both score steps on the same input proves the claim.
\end{proof}

For example, take $Z_0\sim\mathcal N(0,I_2)$, $c=D=0$, $\beta=1$, $t=0.75$, $s=1$ and $\varepsilon=1/4$. Equation~\eqref{sl:q} gives $q=-0.04515$ to five decimal places. If $P$ is the coordinate variance of $MX_t$, clipping $q$ at zero leaves a relative variance error of $5.81\times10^{-3}$. The score step multiplies positions by $1+q/(2P)$, so the excess variance is only $q^2/(4P)$. This reduces the relative error to $8.40\times10^{-6}$.

\subsection{Fitting the transition from two clouds}\label{sl:fitsec}

For constant $\beta,c,D$ with known fast variance and $\mathbb E|Z_0|^3<\infty$, let $m_t$ be the observed mean vector. Write $V_t,K_t$ for the variance and third central moment along a fixed unit vector. For $h>0$ put $u=t+h$ and $J_j=\int_0^h e^{j\beta r}dr$. Independent Gaussian addition preserves the third cumulant, so $K_u=e^{3\beta h}K_t$. When $K_t\ne0$, combining this identity with the first two moments gives
\begin{equation}\label{sl:inverse}
 \beta=\frac{\log|K_u/K_t|}{3h},\qquad c=\frac{m_u-e^{\beta h}m_t}{J_1},\qquad
 D=\frac{V_u-a_u-e^{2\beta h}(V_t-a_t)}{2J_2}.
\end{equation}

\begin{proposition}\label{sl:fit}
Suppose $\mathbb E|Z_0|^6<\infty$ and $|K_t|\ge k>0$. Plug empirical moments (divisor $N$) from $N$ independent particles per cloud into \eqref{sl:inverse}, clipping $\widehat\beta$ to a compact interval containing $\beta$ before substitution and $\widehat D$ to $[0,\infty)$. Use fixed values if a sample third moment vanishes. As $h\downarrow0$, $N\to\infty$, the joint error is $O_{\mathbb P}(1/(h\sqrt N))$ for independent clouds. For $N$ independent paths observed twice with labels erased it is $O_{\mathbb P}((1+\sqrt{D/h})/\sqrt N)$.
\end{proposition}
\begin{proof}
Let $z_t$ collect raw moments through degree three and $d_t$ their sampling errors. The affine law and \eqref{sl:variance} give $z_u-z_t=O(h)$ and uniformly bounded sixth moments, so $d_t,d_u=O_{\mathbb P}(N^{-1/2})$. On shared paths, \eqref{sl:model} gives $\|X_u-X_t\|_6\le C(h+\sqrt{Dh})$. H\"older's inequality gives the same order in $L^2$ for differences of raw monomials. Averaging their centred differences gives $d_u-d_t=O_{\mathbb P}((h+\sqrt{Dh})/\sqrt N)$.

For $f=m,V,\log|K|$ as functions of raw moments, first and second derivatives are bounded near both vectors since $|K_u|\ge k/2$ for small $h$. With probability tending to one, the sampling error of $f(z_u)-f(z_t)$ is bounded by $C(|d_u-d_t|+h|d_t|)$, by applying the mean value bound to $f(z+d)-f(z)$ first in $d$, then in $z$. Dividing by $3h$ gives the drift rate. For $c,D$ the errors are bounded by $C(|d_u-d_t|/h+|d_t|+|\widehat\beta-\beta|)$ since $J_j\asymp h$, $\partial_\beta J_j=O(h^2)$ and $|e^{j\beta h}-1|+|\partial_\beta e^{j\beta h}|=O(h)$ on the compact interval. Clipping cannot increase the respective errors.
\end{proof}

For a fixed horizon $\Delta>0$ within the model interval assume the true $q$ from $u$ to $u+\Delta$ satisfies $q\ge q_*>0$. Denote the parameter rate by $r_{N,h}$. Conditional on the data, use an input law $\nu_u$ of finite second moment and independent centred Gaussian noise, so $\widehat\mu_{u+\Delta}=G_{\max(\widehat q,0)}*(\widehat F_\#\nu_u)$. Then
\[
 W_2(\widehat\mu_{u+\Delta},\mu^\varepsilon_{u+\Delta})
 \le C W_2(\nu_u,\mu_u^\varepsilon)+O_{\mathbb P}(r_{N,h}).
\]
Couple the inputs optimally and use the same standard Gaussian. The fitted multiplier is bounded. On the true input, the $L^2$ error of $\widehat F$ and the absolute error in $\widehat q$ are bounded by a constant times the joint parameter error, by compactness in $\beta$ and linearity in $c,D$. The noise scale error is at most $|\widehat q-q|/\sqrt{q_*}$. Matching the variance alone would not give this conclusion. In one dimension, even with exact parameters, a symmetric two-point noise of variance $q>0$ multiplies the characteristic function by $\cos(\sqrt q\,z)$ instead of $e^{-qz^2/2}$. The two products differ near zero, where the input characteristic function is nonzero.

Skewness matters. For $Z_0\sim\mathcal N(0,I_d)$, $c=0$, take $\beta=0$ or $-1$ and set $D=(1+h-e^{2\beta h})/(2J_2)$. Both choices give the same observed laws at $0$ and $h$. The slow variances at $2h$ are $1+h+e^{2\beta h}h$, which differ. Thus even exact knowledge of these two marginals can leave the forecast ambiguous.

\begin{figure}[tbp]
\centering
\includegraphics[width=.95\linewidth]{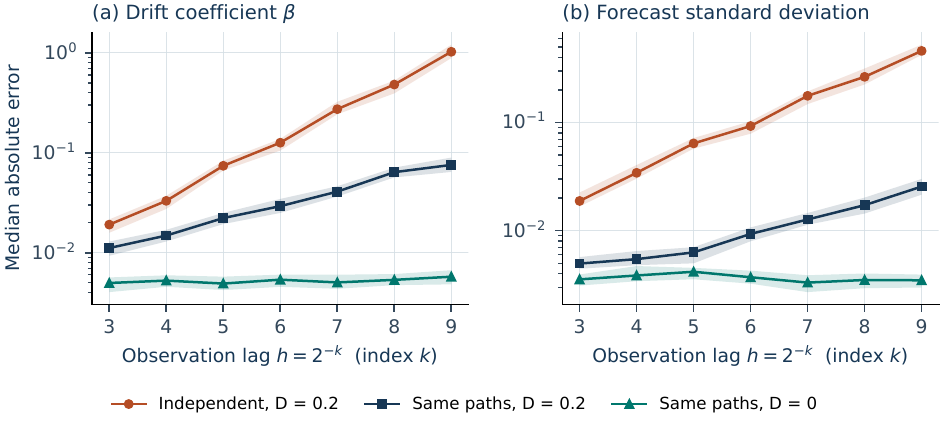}
\caption{Median absolute errors over 256 replicates. The forecast uses the empirical law at $h$ and the fitted affine variance formula at $h+0.4$, with negative fitted increments clipped to zero. Shading gives pointwise 95\% percentile bootstrap intervals for the medians from 2,000 resamples of whole replicates.}\label{sl:fitfig}
\end{figure}

For a numerical check, take $Z_0=2.5(H-0.2)+0.25U$ with independent $H\sim\mathrm{Bernoulli}(0.2)$ and $U\sim\mathcal N(0,1)$, so $K_0=1.5$. With $\beta=-0.5$, $c=0.25$, $\varepsilon=0.08$ and $N=16{,}384$, we fitted $\beta$ on $[-3,2]$ from snapshots at $0,h$ for $h=2^{-3},\ldots,2^{-9}$ using 256 replicates per setting. At $D=0.2$ the median absolute error rose from $0.0191$ to $1.026$ for independent clouds and from $0.0111$ to $0.0756$ for shared paths. With $D=0$ on shared paths the median stayed between $0.0049$ and $0.0058$. Figure~\ref{sl:fitfig} also shows the effect on the predicted standard deviation. At the shortest lag with $D=0.2$, the fitted drift hit a clipping boundary in 25 of 256 independent-cloud replicates.

\subsection{Tail probabilities at growing thresholds}\label{sl:tails}

For a centred isotropic Gaussian in two dimensions with coordinate variance $v>0$, integrating the radial density gives $S_v(R)=\exp(-R^2/(2v))$. A variance error $e>-v$ therefore gives
\begin{equation}\label{sl:survival}
 \log\frac{S_{v+e}(R)}{S_v(R)}=\frac{eR^2}{2v(v+e)} .
\end{equation}
At fixed $s>0$ the iterated first-order update of Theorem~\ref{sl:step} with all $q_1\ge0$ has $e=r_s\sim2\varepsilon^2$. If $v\to v_0>0$, the ratio tends to one for $R=o(1/\varepsilon)$ but to $\exp(c^2/v_0^2)$ at $R=c/\varepsilon$.

Given $N$ independent draws from $G_v$ in two dimensions with $v$ in a nondegenerate compact interval in $(0,\infty)$, one can estimate $S_v(R_N)$ at deterministic $R_N\to\infty$ with vanishing relative error in probability uniformly in $v$ if and only if $R_N^4/N\to0$. The average of $|X|^2/2$ has variance $v^2/N$. After clipping to this interval, \eqref{sl:survival} gives log error $O_{\mathbb P}(R_N^2/\sqrt N)$ uniformly. Conversely, compare an interior $v$ with $w=v(1+\alpha/\sqrt N)$ for fixed $0<\alpha<1$. The product relative entropy is $N[v/w-1+\log(w/v)]=N\int_0^{\alpha/\sqrt N}x(1+x)^{-2}dx\le\alpha^2/2$, so total variation is at most $\alpha/2$ by Pinsker's inequality. If the condition fails, \eqref{sl:survival} separates the log probabilities by a positive constant along a subsequence. Uniform relative consistency would yield a test with both errors tending to zero by selecting the closer log probability (breaking ties or a nonpositive estimate arbitrarily), a contradiction.

\paragraph{A one-percent event.}
For $Z_0\sim\mathcal N(0,I_2)$, take $\beta=-0.8$, $c=0$, $D=0.15$, $t=0.5$, $s=0.75$ and $\varepsilon=1/4$. The true coordinate variance at $s$ is $v\simeq0.68844$. We start from the true law at $t$ and use the one-percent radius $R=\sqrt{2v\log100}$. Adding only the slow variance $B$ predicts $0.245\%$ survival. Adding $B+a_s$ predicts $1.749\%$ because it counts the transported fast variance twice. Using $q_1$ gives $1.337\%$. In 128 independent runs with 4,096 particles each and common draws across rules, the corresponding empirical percentages were $0.249$, $1.787$ and $1.352$, with standard errors $0.007$, $0.020$ and $0.017$ percentage points. The exact correction gave $1.016\%$ with standard error $0.015$ percentage points.

\paragraph{An obstruction beyond the Gaussian model.}\label{sl:obstruction}
Let $A_t=X_t$ in \eqref{sl:model} with $b=D=0$ and $Z_0$ standard normal in one dimension. Add $\varepsilon^2tH$ independently, taking $H$ standard normal or a centred unit-variance rescaling of a variable with density proportional to $(1+x^2)^{-3}$. The two laws have identical means and variances and lie within $\sqrt2\varepsilon^2t$ in $W_2$ by sharing $A_t$ and taking independent additions. Both densities equal $\phi+\varepsilon t\phi''+O_{L^1}(\varepsilon^2)$ for the standard normal density $\phi$. Indeed, expand $H_{a_t}\phi$ in variance with $L^1$ remainder at most $a_t^2\|\phi^{(4)}\|_1/8$, then use centring to bound the extra $L^1$ change by $\varepsilon^4 t^2\|\phi''\|_1/2$. Yet at fixed $t,\varepsilon>0$ one tail is Gaussian and the other decays as $R^{-5}$. To see the latter, restrict to $|A_t|\le\sqrt R$ and bound the threshold for the added term by $R\pm\sqrt R$. The discarded Gaussian probability is negligible. Thus a first-order density expansion and exact covariance leave the tail class undetermined.

\section{Two-lag diagnostics for Brownian motion}\label{df:section}

For planar Brownian motion $X_t=X_0+\sqrt{2}\,W_t$ with independent
$X_0\sim\mathcal N(0,I_2)$, the optimal map from time zero to $h$ is
the convex gradient $x\mapsto ax$, $a=\sqrt{1+2h}$, since it gives the required Gaussian covariance. The velocity $v_h(x)=b_h x$,
$b_h=2/(1+a)$, tends to $x$ although the drift is zero. Comparing two
lags means resolving a much smaller field. With $g=\sqrt{1+4h}$ and
$c_h=b_h-b_{2h}$,
\begin{equation}\label{df:signal}
 D(h)=\|v_h-v_{2h}\|_{L^2(\mu_0)}=\sqrt{2}\,c_h
      =h/\sqrt{2}+O(h^2).
\end{equation}

Let $X,Y,U$ be clouds of size $N$ at times $0,h,2h$. We either sample
all $3N$ points independently or sample $N$ independent paths and shuffle
the targets. Both fits use the same $X$. Exploiting symmetry, we fit the radial map $x\mapsto (r_Y/r_X)x$, where
$r_X^2=(2N)^{-1}\sum_i |X_i|^2$ and similarly for $Y,U$. Subtract the
identity and divide by the lag to obtain $\widehat v_h,\widehat v_{2h}$.
Write $\|f\|_N^2=N^{-1}\sum_i|f(X_i)|^2$ and
$\widehat d=\widehat v_h-\widehat v_{2h}$. Here the diagnostic
$D_N=\|\widehat d\|_N$ discards direction. To evaluate it we also record
the relative errors
\[
 E_v=\frac{\|\widehat v_h-v_h\|_N}{\sqrt{2}\,b_h},
 \qquad E_d=\frac{\|\widehat d-c_h\mathrm{Id}\|_N}{\sqrt{2}\,c_h},
 \qquad I_N=\frac{\|\widehat v_h-\mathrm{Id}\|_N}{\sqrt{2}}.
\]

\begin{proposition}[Two-lag calibration]\label{df:calibration}
Take $(p,\kappa,\lambda)=(2,1/2,3/8)$ for independent clouds and
$(1,1,1/2)$ for paths. As $N\to\infty$ and $h\downarrow0$,
\begin{equation}\label{df:constants}
 Nh^p\,\mathbb E E_v^2\to\kappa,\qquad
 Nh^{p+2}\,\mathbb E E_d^2\to4\lambda .
\end{equation}
For all large $N$, minimizers exist over $0<h\le1$ for both $\mathbb E I_N^2$ and
$\mathbb E D_N^2$. They are asymptotic to $h_*=(2p\kappa/N)^{1/(p+2)}$
and $h_*(\lambda/\kappa)^{1/(p+2)}$, respectively.
\end{proposition}
\begin{proof}
The standardised radii $(R_0,R_1,R_2)=(r_X,r_Y/a,r_U/g)$ are Gaussian
lengths divided by $\sqrt m$, $m=2N$. In the original particle order
the coordinate correlations $(\rho_{01},\rho_{02},\rho_{12})$ are
$(0,0,0)$ or $(1/a,1/g,a/g)$. Uniformly in those correlations,
\[
 C_{ij}:=1-\mathbb E[R_iR_j]
 =\frac{1-\rho_{ij}^2}{2m}\{1+O(m^{-1})\}.
\]
Indeed, let $A_k$ be the squared norm of the degree-$2k$ Hermite
projection of $f(z)=|z|/\sqrt m$ under standard Gaussian measure.
Only even degrees occur. For jointly Gaussian $Z,Z'$ with standard marginals and
cross-covariance $\rho I_m$, multiplying the generating functions
$e^{t\cdot z-|t|^2/2}=\sum_\alpha H_\alpha(z)t^\alpha/\sqrt{\alpha!}$
and taking expectations gives
$\mathbb E[H_\alpha(Z)H_\beta(Z')]=\delta_{\alpha\beta}\rho^{|\alpha|}$.
The system is complete since any $L^2$ function orthogonal to it has an
entire Gaussian-weighted Laplace transform with all derivatives zero
at the origin, so vanishes by Fourier uniqueness. Thus
$C_{ij}=\sum_{k\ge1}A_k(1-\rho_{ij}^{2k})$.
Integration by parts gives
$\langle\partial_l f,H_\alpha\rangle=\sqrt{\alpha_l+1}\langle f,H_{\alpha+e_l}\rangle$
by smoothing $|z|$ to $\sqrt{|z|^2+\epsilon^2}$ and passing to the limit by dominated convergence.
By Parseval $\sum 2kA_k=\mathbb E|\nabla f|^2=1/m$, so $C_{ij}\le (1-\rho_{ij}^2)/(2m)$. For the reverse estimate, symmetry and Gaussian
integration by parts give $\mathbb E[f(Z)(Z_l^2-1)]=\mathbb E f(Z)/m$
and zero mixed coefficients. Hence $A_1=(\mathbb E f)^2/(2m)$, where
$(\mathbb E f)^2\ge1-1/(2m)$ by the upper bound at zero correlation.

The empirical norm cancels the fitted denominator $r_X$. Set
$e=a(R_1-R_0)/h$ and $e'=g(R_2-R_0)/(2h)$. Then
$b_h E_v=|e|$, $c_h E_d=|e-e'|$, and
\[
 h^2\mathbb E e^2=2a^2 C_{01},\quad
 h^2\mathbb E(e')^2=g^2C_{02}/2,\quad
 h^2\mathbb E(ee')=ag(C_{01}+C_{02}-C_{12})/2 .
\]
The common source contributes even for independent clouds. Uniformly
on $0<h\le1$, using $1-\rho_{ij}^2=O(h)$ for paths, we obtain
\[
 Nh^p\big(\mathbb E e^2,\mathbb E (e-e')^2\big)=
 \begin{cases}
 (a^2/2,\ a^2/2+g^2/8-ag/4)&\text{independent},\\
 (1,\ 3/2-(a^2+g^2)/(2ag))&\text{paths}
 \end{cases}
 +O(N^{-1}).
\]
Since $b_h\to1$ and $c_h\sim h/2$, this proves \eqref{df:constants}.
Now $I_N=|(b_h-1)R_0+e|$ and $D_N/\sqrt2=|c_hR_0+e-e'|$.
Since $\mathbb E(R_0 e)=-a C_{01}/h$ and
$\mathbb E(R_0 e')=-g C_{02}/(2h)$, the cross terms are
$O(h^{2-p}/N)$. Both $\mathbb E I_N^2$ and $\mathbb E D_N^2/2$ have the form
\[
 h^2/4+L/(Nh^p)+o\big(h^2+1/(Nh^p)\big),\qquad L=\kappa,\lambda .
\]
For large $N$ these continuous losses diverge at zero by the uniform
bound above and converge uniformly to positive squared biases on
each $[\delta,1]$. Comparison with $h_*$ forces minimizers to tend
to zero with $w=h/h_*$ bounded above and away from zero. After division
by $h_*^2$ the uniform limit there is $w^2/4+Lw^{-p}/(2p\kappa)$,
uniquely minimized at $(L/\kappa)^{1/(p+2)}$.
\end{proof}

For the radial fit, vanishing relative mean square error requires
$Nh^p\to\infty$ for velocity and $Nh^{p+2}\to\infty$ for its change
across lags. The latter costs a factor $h^{-2}$ in particles because the signal shrinks linearly with $h$.

\paragraph{A bias correction with repeated bursts.}
For $L\ge2$ i.i.d.\ triples, put
$S_\ell=(2r_{Y,\ell}-r_{U,\ell}-r_{X,\ell})/(2hu)$, where
$u=\mathbb E R_0=\Gamma(N+1/2)/(\sqrt N\,\Gamma(N))$.
Then $\mathbb E S_\ell=c_h$. With $\nu^2=\operatorname{Var}(S_\ell)$,
\begin{equation}\label{df:crossvar}
 Q_L=\frac{\sum_{\ell\ne j}S_\ell S_j}{L(L-1)},\qquad
 \mathbb E[2Q_L]=D(h)^2,\qquad
 \operatorname{Var}(Q_L)=\frac{4c_h^2\nu^2}{L}+
                         \frac{2\nu^4}{L(L-1)} .
\end{equation}
For $\xi_\ell=S_\ell-c_h$, the terms of
$Q_L-c_h^2=(2c_h/L)\sum_\ell\xi_\ell+\binom L2^{-1}\sum_{\ell<j}\xi_\ell\xi_j$
are pairwise uncorrelated by centring and independence. By Cauchy--Schwarz,
$\nu^2\sim\lambda/(Nh^p)$ because
$uS_\ell=c_hR_0+e-e'$ and $\operatorname{Var}(c_hR_0)=O(h^2/N)$.
As $N\to\infty$, $h\downarrow0$, relative mean-square consistency
is therefore equivalent to $LNh^{p+2}\to\infty$. In the path design, splitting paths before
erasing labels guarantees independence. Splitting each cloud separately
afterwards can put observations from the same path in different groups.

\begin{figure}[tbp]
\centering
\includegraphics[width=.91\linewidth]{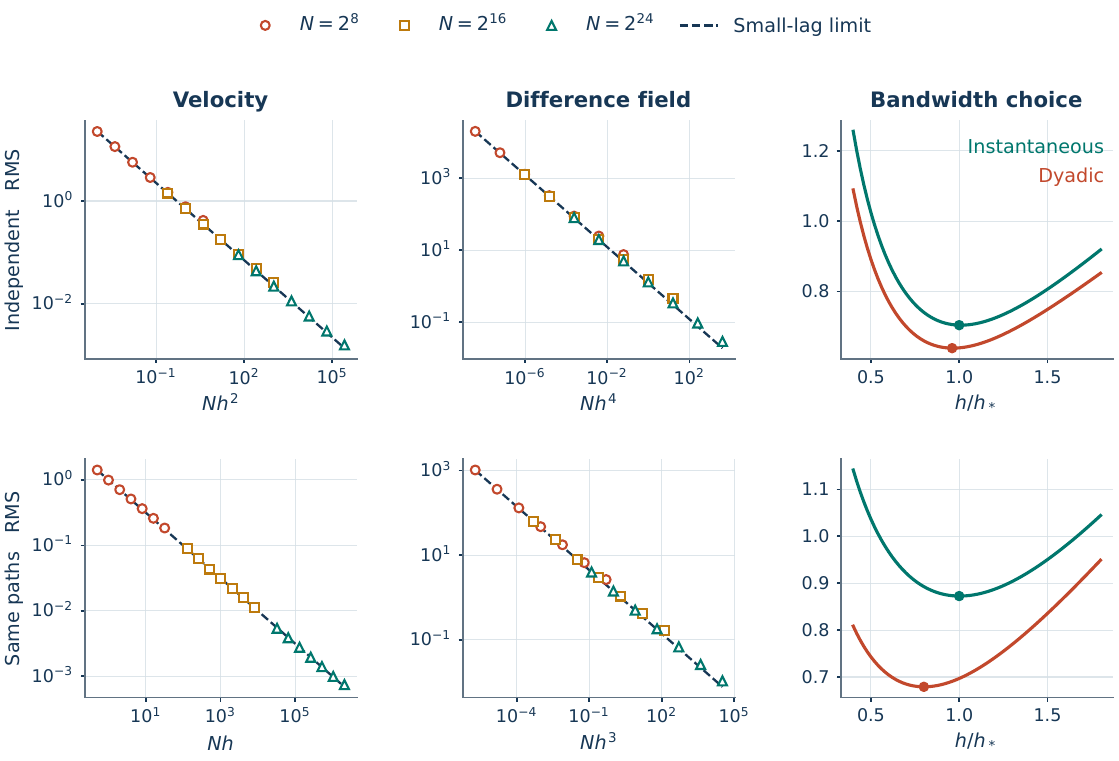}
\caption{Radial fits to Brownian snapshots. Left and centre, relative
root mean square errors versus the effective sample sizes in
\eqref{df:constants}, with their small-lag limits dashed. Right, root
mean squares of $I_N$ and $D_N/\sqrt2$, both divided by $h_*$, at
$N=2^{24}$. Dots mark the minima on the sampled grid.
Each point uses $4{,}096$ independent replicates.}\label{df:collapse}
\end{figure}

\paragraph{Numerical checks.}
At $N=512$ and $h=1/8$ we compared the radial fit with a quadratic-cost assignment of
the two empirical clouds. Over 48 independent replicates on common
paths, the RMS of $E_v$ was $0.108\pm0.009$ for
the radial fit and $1.367\pm0.008$ for assignment. The corresponding
errors for $E_d$ were $1.81\pm0.17$ and $26.86\pm0.15$. Here and below
$\pm$ denotes one Monte Carlo standard error (delta method for RMS). The assignment must reproduce
every observation in the target, whereas the radial fit estimates one
scale. This advantage depends on the model. A translation of a centred
source changes its uncentred second moment only at second order.

To examine the radial fit at larger $N$ (Figure~\ref{df:collapse}),
we drew the three squared radii jointly as the diagonal of a Wishart
matrix divided by $2N$, using the Bartlett decomposition
\cite{df:bartlett} with the three-time covariance of a single coordinate.
At $N=2^{24}$ and $h=1/64$, the RMS of $E_v$ was
$0.01141\pm0.00013$ for independent clouds, yet that of $E_d$ was
$1.315\pm0.015$. For paths these fell to $0.001956\pm0.000022$ and
$0.1835\pm0.0020$. On a grid of $h/h_*$ from
$0.40$ to $1.80$ in steps of $0.02$, the RMS of $I_N$ attained its
minimum at $1.00$ in both designs. The diagnostic minima were $0.96$
and $0.80$, close to the predicted $0.931$ and $0.794$. These are
minima of averages. Individual minima may differ.

For independent clouds at $N=2^{16}$ and $h=1/32$, the average
$D_N^2/D(h)^2$ was $31.78$. Grouping the replicates into $128$ batches
of $L=32$ gave a mean $Q_L/c_h^2$ of $0.723\pm0.182$, with $63$
negative estimates. The correction removes a large positive bias but
the sign remains unreliable at this lag.

\paragraph{Sensitivity of lag selection.}
The rule in \eqref{eq:lepski} uses single-burst error bounds. We tested it at nine lags $h=2^{-j}$, $1\le j\le9$, using 64 independent batches of 64 bursts at each lag. To estimate the initial coefficient $b_0=1$, set $Z_h=(r_Y-r_X)/(hu)$ and $Z_{2h}=(r_U-r_X)/(2hu)$. Then $\mathbb E Z_h=b_h$ and
\[
 \operatorname{Var}(Z_h)=\frac{(a-1)^2(1-u^2)+2aC_{01}}{h^2u^2}
 \le \frac{(a-1)^2+a(1-\rho_{01}^2)}{4Nh^2(1-1/(4N))}
 \le \frac1{Nh^p}.
\]
The last inequality uses $a-1\le h$, $a\le\sqrt3$ and, on paths, $a(1-\rho_{01}^2)=2h/a$. Since $2h\le1$, the triangle inequality bounds the standard deviation of $2Z_h-Z_{2h}$ by $s_h=3/\sqrt{Nh^p}$. We compared \eqref{eq:lepski} at this bound with choosing the largest lag whose batch mean differs from each smaller-lag mean by at most three times the root sum of their squared sample standard errors.

With independent clouds and $N=2^{16}$, the majority rule always chose $h=1/2$ for the second-order estimate, giving RMS error $0.07485$. The batch-mean rule chose $1/8$ in 48 of 64 trials but had RMS error $0.16945$. Two choices of $1/512$ produced estimates $1.918$ and $1.990$. An outlier at the smallest lag can veto every larger candidate, while the smallest lag itself faces no comparison.

\section{Rank velocities and one-step forecasts}\label{ap:apps}

For laws on the line with finite second moments, use left-continuous quantiles $Q_t$ and the $L^2(0,1)$ norm. Coupling equal ranks is optimal even when an atom must split. Random fluctuations of the atom boundaries then affect transport loss \cite{ap:sm}.
At the forecast origin $t$ we use the backward secant
$D_h=(Q_t-Q_{t-h})/h$ on $(0,1)$ and denote its empirical analogue by
$D_h^N$. The distinction between estimating a field and estimating
its integral already appears with two sites.

\subsection{Counting movers and locating the moving ranks}

Suppose a particle starts at zero with probability $p\in(0,1)$ and
at one otherwise. A zero moves to one with probability $ch/p$,
$0<ch<p$, and all other particles stay put. From the histograms of
$N$ independent copies we can count movers without knowing their
identities. The population field is $D_h=h^{-1}\mathbf 1_{(p-ch,p]}$,
with integral $c$ and squared norm $c/h$. Write
$R_N=\|D_h^N-D_h\|_2^2/\|D_h\|_2^2$ and
$M_N=(c^{-1}\int_0^1 D_h^N(u)\,du-1)^2$.

\begin{theorem}[Resolution of a moving boundary]\label{ap:binary}
Fix $p,c$. As $N\to\infty$, $h\downarrow0$,
\begin{equation}\label{ap:count}
 \mathbb E M_N=\frac{1-ch}{Nch},\qquad
 R_N\xrightarrow{\mathbb P}0\quad\Longleftrightarrow\quad Nh^2\to\infty .
\end{equation}
If $Nh^2\to\lambda\in(0,\infty)$, then
$R_N\Rightarrow 2\min\{|Z|/(c\sqrt{\lambda}),1\}$, with convergence
of expectations, where $Z\sim\mathcal N(0,p(1-p))$. If $Nh^2\to\infty$,
then $\sqrt N h\,\mathbb E R_N\to 2\mathbb E|Z|/c$.
\end{theorem}
\begin{proof}
Let $\widehat p$ be the initial fraction of zeros and $B$ the count
of movers. Since $B\sim\operatorname{Bin}(N,ch)$ and
$\int D_h^N=B/(Nh)$, the first identity follows. The empirical
interval is $(\widehat p-B/N,\widehat p]$. Since $R_N$ is the symmetric difference length divided by $ch$,
translating the population interval on $\mathbb R$ to the same right endpoint gives
\[
 \left|R_N-2\min\left\{\frac{|\widehat p-p|}{ch},1\right\}\right|
 \le \frac{|B/N-ch|}{ch}.
\]
The expected bound is at most $\sqrt{(1-ch)/(Nch)}$, hence
$O(\sqrt h)$ after multiplication by $\sqrt N h$. Write $Z_N=\sqrt N(\widehat p-p)\Rightarrow Z$.
At critical scaling the comparison term is bounded and the error vanishes in $L^1$.
When $Nh^2\to\infty$, the scaled comparison term
$2\min\{|Z_N|/c,\sqrt N h\}$ converges in law to $2|Z|/c$ and
is uniformly integrable by the bounded second moments.
Conversely, along a subsequence with $\sqrt N h\le K$,
the event $\sqrt N(\widehat p-p)<-cK$ has limiting probability strictly
above zero. The intervals are then disjoint and $R_N\ge1$.
\end{proof}

These rates also describe the minimax risks when $p,c$ range over
fixed nondegenerate compact intervals inside $(0,1)$ and $(0,\infty)$,
respectively. For small $h$ the squared relative risks for the field and its integral
have orders $1\wedge(\sqrt N h)^{-1}$ and $1\wedge(Nh)^{-1}$. For the upper bounds, use the empirical estimates above or zero when the respective rate is one. For the converse,
start at the interval midpoints. Even with labels, the three transition
probabilities are $(p-ch,ch,1-p)$. Changing $p$ by $\eta/\sqrt N$
gives squared relative field separation $2\min\{1,\eta/(ch\sqrt N)\}$.
Changing $c$ instead by $\eta\min\{1,(Nh)^{-1/2}\}$ gives the required
squared separation up to constants since $c$ stays bounded away from zero and infinity.
For either change, from probabilities $P$ to $P'$, the product relative entropy is bounded by
$N\sum_l(P_l-P'_l)^2/P'_l\le CN[(\Delta p)^2+h(\Delta c)^2]\le C\eta^2$.
For fixed small $\eta$, Pinsker's inequality bounds total variation by $1/2$.
At one parameter the nearer-point test errs with probability at least $1/4$, forcing estimation error at least half the separation in norm. At $p=0.6$, $c=0.75$, $h=0.01$ and $N=8192$, the
mean losses in $20{,}000$ multinomial draws were $1.0366\pm0.0046$
for the field and $0.01627\pm0.00016$ for its integral.

\subsection{Projected velocities under feedback}\label{ap:sim}

For interacting particles, endpoint errors can be correlated. Fix a grid $x_1<\cdots<x_J$
with state $S_j^N=(p_j^N,q_j^N)$ of site fractions and average marks.
Conditionally on the history, all agents draw independently.
At site $l$ the outcome $Y_l(q_j^N)=(e_r,m)$ is a next-site indicator
and mark from a finite alphabet. The probabilities admit $C^1$
extensions near the convex hull of the marks and zero. The next state
averages all outcomes. Define $F(p,q)=\sum_l p_l\mathbb E Y_l(q)$,
$C(p,q)=\sum_l p_l\operatorname{Cov}(Y_l(q))$ and $s_{j+1}=F(s_j)$,
with $s_j=(p_j,q_j)$ and $s_0=(p_0,0)$. Initially sites are i.i.d.\ with law $p_0$ and marks vanish.
Conditioning on the site avoids counting the initial fluctuations twice.

Extend continuous $\psi$ on $[0,1]$ constantly past each endpoint. Put $\Psi(v)=\int_0^v\psi$ and
$B_\psi(p)=\int_0^1\psi Q_p$. Summing over quantile steps gives
\[
 B_\psi(p)=x_J\Psi(1)-\sum_{l<J}(x_{l+1}-x_l)
                     \Psi\Big(\sum_{r\le l}p_r\Big).
\]
Thus the velocity coefficient $(B_\psi(p_k)-B_\psi(p_i))/h$ for
steps $i<k$ separated by $h$ is differentiable even at empty sites. Let $d_j$ be its
gradient in state $s_j$, zero except at the endpoints.

\begin{proposition}[Fixed-horizon fluctuations]\label{ap:clt}
For fixed $i,k,h$ and grid, taking $D_h=(Q_{p_k}-Q_{p_i})/h$,
$\sqrt N\int_0^1 \psi(u)(D_h^N(u)-D_h(u))\,du
\Rightarrow\mathcal N(0,\sigma_\psi^2)$, where
\begin{equation}\label{ap:adj}
 a_k=d_k,\quad a_j=d_j+DF(s_j)^\top a_{j+1},\qquad
 \sigma_\psi^2=a_0^\top C_0a_0+\sum_{j<k}a_{j+1}^\top C(s_j)a_{j+1}
\end{equation}
and $C_0$ has site block $\operatorname{diag}(p_0)-p_0p_0^\top$
and zeros elsewhere.
\end{proposition}
\begin{proof}
Conditional variances of state averages are $O(1/N)$, so $S_j^N\to s_j$
in probability by induction. For fixed $v$, independence and bounded
outcomes give the conditional characteristic function of
$\sqrt N(S_{j+1}^N-F(S_j^N))$ as
$\exp\{-v^\top C(S_j^N)v/2+O_v(N^{-1/2})\}$ by Taylor expansion.
The remainder is uniform in the past. The conditional characteristic function
thus converges in $L^1$ to a constant, so its expectation against any
past characteristic factor asymptotically factorizes. Starting from
the multinomial limit $Z_0$, induction gives independent Gaussian
innovations $\xi_{j+1}$ of covariance $C(s_j)$, independent of $Z_0$.
At each step tightness of $\sqrt N(S_j^N-s_j)$ makes the scaled Taylor
remainder of $F$ vanish in probability. Hence the joint limits satisfy $Z_{j+1}=DF(s_j)Z_j+\xi_{j+1}$, as in finite-horizon
mean-field analyses \cite{ap:gast}. The delta method gives the limit
$\sum_j d_j^\top Z_j=a_0^\top Z_0+\sum_{j<k}a_{j+1}^\top\xi_{j+1}$.
Taking its variance proves \eqref{ap:adj}. The recursion concerns fixed endpoints. A lag shrinking with $N$ would require separate control of the factor $1/h$.
\end{proof}

\subsection{Extrapolation in two systems with hidden states}\label{ap:results}

At $N=2048$ we compared six forecasts against a continuation of the
same simulation. For sorted clouds $q_0,q_1,q_2$ at $t,t-h,t-2h$ let
$b=(q_0-q_1)/h$ and $a=(q_1-q_2)/h$. Project onto cubics in the ranks
$(j-1/2)/N$ by least squares, writing $P$ for this projection.
Hold, LOT, Shift, Cubic and Gated forecast $q_0+\Delta v$ with
$v=0,b,\overline b,Pb,\alpha Pb$, respectively. We clip
$\alpha=\langle Pa,Pb\rangle/\|Pa\|^2$ to $[0,1]$ and use zero when
$Pa=0$. This heuristic alone uses the third cloud. Tagged extrapolates
individual displacements using privileged labels. We sort the predictions
again and compute empirical $W_2$ as the RMS difference of order statistics.
For traders we first clip forecasts to $[-1,1]$.

\begin{figure}[tbp]
\centering
\includegraphics[width=.94\linewidth]{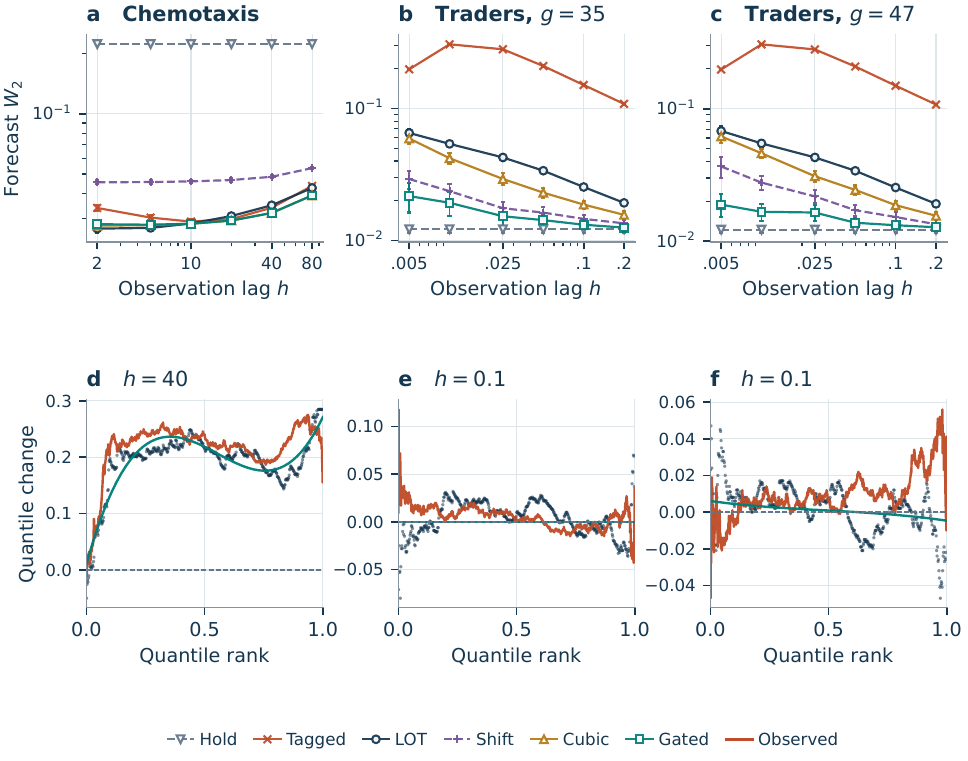}
\caption{One-step forecast errors at $N=2048$. Top, mean $W_2$ with
whiskers of $1.96$ Monte Carlo standard errors. Lags share trajectories
within each replicate. Bottom, quantile changes in the first run ($h=40$ for cells, $0.1$ for traders).
Red gives the simulated outcome, teal the gated forecast and navy dots
every fourth rank of the reordered LOT forecast.}
\label{ap:predfig}
\end{figure}

\paragraph{Chemotaxis.}
We used the six-motor model of Setayeshgar et al.~\cite{ap:set}
with the signal and speed of Karris et al.~\cite{karris}. Cells start
evenly spaced on $[4,6]$. For the $\mathcal N(6.5,1.35^2)$ density $S$,
set $f=15S/(1+S)$. Excitation and adaptation obey
$\dot u_1=(f(x)-u_2-u_1)/0.1$ and $\dot u_2=(f(x)-u_2)/100$,
starting from $(0,f(x))$. With $y=2.95-5u_1$ and
$b(y)=(1+(3.1/y)^{10.3})^{-1}$, the counterclockwise-to-clockwise
rate is $10.3b(y)/y$ and the reverse rate is $10.3(1-b(y))/y$.
We initialize the six motors independently at equilibrium for $y=2.95$.
Each step of size $\delta=1/16$ uses independent exact two-state transitions at frozen
$y$. A cell runs at speed $0.003$ if at least three motors now turn
counterclockwise, choosing a fresh fair direction at the start of each
run (also initially). Otherwise it rests. We update $(u_1,u_2)$
by forward Euler at the new position. The rates remain well defined.
Indeed $|f'|<1.9$ by bounding $15|S'|/(1+S)^2$ separately on
$|x-6.5|\le2(1.35)$ and its complement. Thus $d_j=|f(x_{j+1})-u_{2,j}|$
satisfies $d_j\le1.9(0.003)\delta+(1-\delta/100)d_{j-1}$ with $d_{-1}=0$.
Hence $d_j\le0.57$ and the convex Euler update gives $|u_{1,j}|\le0.57$,
so $y\ge0.10$. We forecast from $t=200$ over $\Delta=95$ in 32 independent
systems, using $h\in\{2,5,10,20,40,80\}$.

At $h=2$ the mean LOT error was $0.02668\pm0.00061$, compared with
$0.2226$ for holding. At $h=40$ the cubic projection reduced mean
$W_2$ from $0.03491$ to $0.03196$ (paired reduction
$0.00296\pm0.00031$), yet raised the average absolute error of the
$1\%$ and $99\%$ quantiles from $0.03774$ to $0.04321$. Halving the
step in ten further runs changed the mean reference position from
$5.508$ to $5.477$, a shift comparable to the forecast error itself.

\paragraph{Trading preferences.}
In a discretization of Fabiani et al.~\cite{ap:fab}, preferences decay
by $e^{-\delta}$ per bin of length $\delta=10^{-3}$. Given previous
buy and sell fractions $q^\pm$ (initially zero), set $u_\pm=20\delta+gq^\pm$,
$z=u_++u_-$. After decay, agents independently jump by $+0.075$ or $-0.072$ with
probabilities $(1-e^{-z})u_\pm/z$, or make no jump with probability $e^{-z}$.
Reaching or crossing either threshold $\pm1$ records a trade
and resets preference to zero. Other values are clamped to $[-0.999,0.999]$ and rounded independently to adjacent grid points (spacing $0.001$) to preserve each clamped conditional mean. The two trade indicators are marks in Proposition~\ref{ap:clt}, whose smoothness condition holds since $z\ge40\delta$ on the feedback simplex. Initial values are i.i.d.\ from $\mathcal N(0.08,0.32^2)$ truncated
to $(-1,1)$ and assigned to the nearest grid site. We forecast from
$t=0.4$ over $\Delta=0.2$ in 64 independent systems per feedback value,
taking $h\in\{0.005,0.01,0.025,0.05,0.1,0.2\}$.

Holding gave the smallest mean $W_2$ at all six lags for both $g=35$
and $47$ (Figure~\ref{ap:predfig}). At $g=47$, $h=0.1$, the deterministic
mean velocity was $0.01691$. Equation~\eqref{ap:adj} with $\psi=1$
predicted a standard deviation $\sigma_\psi/\sqrt N=0.04435$, close to the measured
$0.04725$ and well above the signal. Gating reduced the LOT error
from $0.02540$ to $0.01319$ but still exceeded holding by
$0.00097\pm0.00031$ in paired comparisons. Halving the grid spacing and time step in 24 further runs gave
errors of $0.01272$ for holding, $0.01353$ for gating and $0.02500$
for LOT. The target here is the distribution of simulated preferences.

\paragraph{What the current cloud leaves out.}
Neither simulator has a unique next law given the current visible law
alone. For cells at a common position with identical $y>0$ and all motors turning counterclockwise,
reversing a common direction changes the next conditional mean by $2(0.003)\delta\pi$,
where $\delta=1/16$ and $\pi>0$ is the probability of running after the motor update.
For traders all at zero, swapping feedback $(r,0)$ for $(0,r)$,
$0<r\le1$, $Nr$ integral, changes the next conditional mean by
$(0.075+0.072)gr(1-e^{-z})/z$, $z=40\delta+gr$, $\delta=10^{-3}$.
Since $W_2$ dominates the absolute difference of means, a common
forecast incurs at least half this gap in one state, also in expected
$W_2$ against the empirical next cloud by Jensen's inequality. The comparison allows different hidden initial states. A longer observation history might distinguish them.

\section{Discussion}\label{sec:end}

What survives the loss of particle labels depends on the quantity being measured. At long wavelengths a particle contributes almost the same Fourier phase to two nearby snapshots. Subtraction preserves this cancellation in the empirical measures. In the binary model, subtraction even counts the movers exactly. Locating those movers in rank space is harder because both endpoints of the moving interval inherit the fluctuation of the initial count.

For a smooth field, the sampling error in Theorem~\ref{thm:phase} sets a useful scale for numerical accuracy. Once $J^{-1/d}$ is small compared with the root statistical error, further planes chiefly improve agreement with the fitted field. Likewise, the tracking experiment gives different rankings of initializations depending on whether one measures time to a prescribed residual or forecast error at a fixed computational budget.

The movement bound in \eqref{eq:movement} describes a sampling design. Two uniform marginals could come from particles at rest or from independent resampling. Estimating a useful movement scale without labels or repeated bursts remains an open issue. So does extending the short-time interaction bound to clouds that already share a long history. In such systems a large particle count alone need not give many independent observations.

Finally, a well-estimated velocity can be an inadequate forecast. In the affine model, multiplying the current positions by $M$ also multiplies their accumulated fast variance by $M^2$. In the two agent models, the current positions hide motor directions or recent trading activity. Both effects require information beyond the current position law. A useful next experiment would vary the observation history while holding that law fixed and measure which extra observations reduce the forecast error.

\phantomsection
\end{document}